\documentclass[10pt,twocolumn,letterpaper]{article}

\usepackage[pagenumbers]{cvpr} 

\definecolor{cvprblue}{rgb}{0.21,0.49,0.74}

\usepackage[pagebackref,breaklinks,colorlinks,allcolors=cvprblue]{hyperref}

\def\confName{CVPR}
\def\confYear{2027}

\usepackage{colortbl} 
\definecolor{secgray}{gray}{0.92}
\definecolor{oursblue}{RGB}{232,240,254}
\usepackage{makecell}
\usepackage{kotex}
\usepackage{booktabs, multirow}
\usepackage{amsthm}
\newtheorem{proposition}{Proposition}
\newtheorem*{prop1}{Proposition \ref{prop:fixed_alg}}
\newtheorem*{prop2}{Proposition \ref{prop:reward}}
\usepackage{algorithm}
\usepackage{algorithmic}
\newtheorem{remark}{Remark}

\usepackage{svg}          
\usepackage{subcaption}

\title{Reward Fine-tuning of One-step Generators via Backward Drifting}

\author{%
Jiwoo Yoon\textsuperscript{1}\thanks{Equal contribution.}\quad
Hyunsoo Song\textsuperscript{2}\footnotemark[1]\quad
Hoseong Hwang\textsuperscript{1}\quad
Jaehoon Hahm\textsuperscript{3}\\
Kyumin Choi\textsuperscript{1}\quad
Minjung Gim\textsuperscript{2}\thanks{Corresponding authors:
\texttt{jaewoongchoi@skku.edu} and \texttt{mjgim@nims.re.kr}.}\quad
Jaewoong Choi\textsuperscript{1}\footnotemark[2]\\[2pt]
{\small \textsuperscript{1}Sungkyunkwan University \quad
        \textsuperscript{2}National Institute for Mathematical Sciences}\\
{\small \textsuperscript{3}University of Illinois Urbana-Champaign}%
}

\begin{document}
\maketitle
\begin{abstract}
Reward fine-tuning of one-step generators remains challenging, since existing alignment methods typically rely on tractable likelihoods or multi-step sampling trajectories, neither of which is available in one-step generators. To overcome this, recent works adopt drifting frameworks, which can be understood as a forward Euler discretization of a Wasserstein gradient flow (WGF) toward the target distribution. However, the forward Euler scheme is sensitive to the regularity of the energy, guaranteeing enegy decrease only for smooth energies with sufficiently small step sizes. In this work, we propose \textbf{Backward Drifting}, a stable post-training method for one-step generators based on the backward Euler discretization of the WGF, i.e., the JKO scheme. The backward scheme decreases the energy at every step for any step size and requires no smoothness of the energy. 
By formulating each JKO step as an unbalanced optimal transport problem, we derive a regression objective that requires neither adversarial training nor reward gradients.
On 2D synthetic data, Backward Drifting converges stably across step sizes even when the forward method diverges. Across various image scales and rewards, Backward Drifting performs competitively with existing reward-gradient-free methods. In particular, it achieves state-of-the-art performance on SANA-Sprint with GenEval as the target reward.
\end{abstract}    
\section{Introduction}
\label{sec:intro}

Reward fine-tuning has gained increasing attention as a post-training approach for generative models, since training models from scratch remains data- and compute-intensive. It provides an efficient pathway for aligning pre-trained models with specific objectives, such as human preference \cite{wu2023human,schuhmann2022aesthetic,xu2023imagereward,kirstain2023pick} or text-image alignment \cite{radford2021learning}. Recent works have extensively explored reward fine-tuning for multi-step diffusion and flow models \cite{black2024training,fan2023dpok,fan2025online, dutta2026tilt, dutta2026steer}. However, these methods optimize the reward along the multi-step sampling trajectory or through tractable likelihoods, neither of which is available in a one-step generator. Recent works address this problem with drifting-based methods \cite{jiang2026drifting,wang2026aligning}. Drifting models \cite{deng2026generativemodelingdrifting,han2026one} shift the generated samples toward target samples and train the generator by regression toward the shifted samples. This regression matches the generated distribution to the target distribution using only samples. 

However, existing drifting-based fine-tuning methods rely on the forward Euler discretization of a Wasserstein gradient flow (WGF), which we refer to as \emph{forward drifting}.
The forward scheme guarantees decrease of the energy only when the energy is smooth and the step size is sufficiently small~\cite{halmos2025implicit,santambrogio2017euclidean}. The KL divergence, on which several forward drifting methods build, does not satisfy this smoothness condition, so the forward scheme does not guarantee the decrease even for arbitrarily small step sizes~\cite{xu2024forward,xu2025forward}.
In contrast, the backward Euler scheme, i.e., the JKO scheme~\cite{jordan1998variational}, is guaranteed to decrease the energy for any step size and does not require the energy to be smooth~\citep{santambrogio2017euclidean,salim2020wasserstein,halmos2025implicit}. Recently, S-JKO~\cite{choi2024scalable} trains a one-step generator based on this backward scheme, and \citet{hwang2026reward} extend it to reward fine-tuning. However, both methods solve each backward step by adversarial training, which is known to be unstable~\cite{mescheder2018training}.

Based on this motivation, we propose \emph{Backward Drifting}, a reward fine-tuning method for one-step generators based on the backward discretization of the WGF for more stable and effective convergece to a target distribution. Each backward step is solved as an unbalanced optimal transport (UOT) problem with the reward merged into the transport cost \cite{chizat2018unbalanced,choi2024scalable}. We then derive a drifting-based regression objective for the one-step generator. This objective requires neither adversarial training nor differentiable reward model. Our contributions can be summarized as follows.

\begin{itemize}
    \item We propose \emph{Backward Drifting} as a stable fine-tuning method for one-step generators based on the backward discretization of the WGF. To the best of our knowledge, this is the first drifting framework based on backward scheme.
    \item We prove that the reward-tilted distribution is a fixed point of Backward Drifting and that each step moves toward it in KL divergence for any step size.
    \item Empirically, our method remains stable on 2D synthetic data across step sizes and smoothness levels where the forward method diverges, and achieves competitive post-training performance on MeanFlow, SD-Turbo, and SANA-Sprint up to $1024 \times 1024$ resolution.
\end{itemize}

\section{Background}
\label{sec:Background}

\subsection{Drifting models}
Drifting models train a one-step generator by iteratively shifting the generated distribution toward the target distribution $\rho_{\mathrm{taget}}$ \cite{deng2026generativemodelingdrifting,han2026one,cao2026gradient,lai2026unified}. 
Let $f_\theta$ denote the generator and $\rho_k = (f_{\theta_k})_\# p_\epsilon$ the generated distribution at training step $k$, where $p_\epsilon$ denotes the input noise distribution. At each training step, a drift field $V_k$ is estimated samples of $\rho_k$ and $\rho_{\mathrm{target}}$. The generated samples are shifted along the drift field: 
\begin{equation}
    g_k(x) = x + h \, V_k(x), \quad V_k(x) = V^{+}_{\rho_{\mathrm{taget}}}(x) - V^{-}_{\rho_k}(x),
    \label{eq:drift_shift}
\end{equation}
where $h > 0$ is the step size, $V^{+}_{\rho_{\mathrm{target}}}$ attracts the sample toward the target distribution, and $V^{-}_{\rho_k}$ repels it from the current distribution. The generator is then trained with a regression objective toward these shifted samples:
\begin{equation}
    \mathcal{L}_k(\theta) = \mathbb{E}_{\epsilon \sim p_\epsilon} \big\| f_\theta(\epsilon) - g_k\big(\mathrm{sg}(f_{\theta_k}(\epsilon))\big) \big\|^2,
    \label{eq:drift_loss}
\end{equation}
where $\mathrm{sg}(\cdot)$ denotes stop-gradient. Iteratively minimizing $\mathcal{L}_k$ updates the generated distribution as $\rho_{k+1} = (g_k)_\# \rho_k$  and shifts it toward $\rho_{\mathrm{target}}$. The iterative updates are performed only during training, and inference only requires a single forward pass. This iterative update can be interpreted as a forward discretization of the WGF with the energy functional $\mathcal{F}(\rho) = D_{\mathrm{KL}}(\rho \,\|\, \rho_{\mathrm{target}})$ \cite{gretton2026wasserstein}, as detailed in Section \ref{subsec:BD}

\subsection{Reward fine-tuning}
Reward fine-tuning is a post-training method that makes a pre-trained model generate high-reward samples. Let $f_0$ denote a pre-trained generator with the reference distribution $\rho_0 = (f_0)_\# p_\epsilon$, and let $r : \mathbb{R}^d \to \mathbb{R}$ be a reward function. Reward fine-tuning maximizes the expected reward with a KL regularization toward the reference distribution:
\begin{equation}
    \max_{\rho} \; \mathbb{E}_{x \sim \rho}[r(x)] - \alpha \, D_{\mathrm{KL}}(\rho \,\|\, \rho_0),
    \label{eq:reward_obj}
\end{equation}
where $\alpha > 0$ controls the reward intensity. The maximizer of Eq. \ref{eq:reward_obj} is the reward-tilted distribution:
\begin{equation}
    \rho^{r}(x) = \frac{1}{Z} \exp\!\left(\frac{r(x)}{\alpha}\right) \rho_0(x),
    \label{eq:rw_tilted}
\end{equation}
where $Z$ is the normalizing constant. However, reward fine-tuning of one-step generators is challenging, since existing methods \cite{black2024training,fan2023dpok,fan2025online} rely on tractable likelihoods or multi-step denoising trajectories. Neither is available in one-step generators. To address these challenges, recent works propose sample-based reward fine-tuning methods for one-step generators \cite{jiang2026drifting,lee2026aligning,wang2026aligning,hwang2026reward}. Among them, DrPO \cite{jiang2026drifting} extends drifting models to reward fine-tuning. Specifically, the generated samples are shifted by a forward step along a kernel-based drift field constructed from reward ranks.

\section{Method}

In this section, we propose a reward fine-tuning method for one-step generative models, which we refer to as \emph{Backward Drifting}. 

\subsection{Instability of Forward Drifting} \label{subsec:FB_method}

\paragraph{Drifting as a forward Euler scheme.}
Existing drifting models can be interpreted as forward Euler discretizations of a Wasserstein gradient flow (WGF) \cite{gretton2026wasserstein,han2026one,deng2026generativemodelingdrifting,cao2026gradient}. We therefore refer to them as \emph{forward drifting}. The WGF of an energy functional $\mathcal{F}$ is the evolution of a distribution $\rho_t$ along the steepest descent direction of $\mathcal{F}$: 
\begin{equation}
  \frac{\partial \rho_t}{\partial t}
  = \nabla \cdot \Big( \rho_t \, \nabla \frac{\delta \mathcal{F}}{\delta \rho}(\rho_t) \Big),
  \label{eq:wgf}
\end{equation}
where $\frac{\delta \mathcal{F}}{\delta \rho}(\rho)$ denotes the first variation of $\mathcal{F}$ at $\rho$. Given a step size $h > 0$, the forward Euler step shifts each sample $x \sim \rho_k$ along the velocity field $V_{k}$ at the current distribution $\rho_k$:
\begin{equation}
  g_k^{\mathrm{fwd}}(x) = x + h\, V_k(x), \quad
  V_k(x) = -\nabla \frac{\delta \mathcal{F}}{\delta \rho}(\rho_k)(x),
  \label{eq:fwd}
\end{equation}
and updates the distribution as $\rho_{k+1} = (g_k^{\mathrm{fwd}})_\# \rho_k$. This is exactly the drifting update in Eq.~\ref{eq:drift_shift}, where the drift field is given by the negative Wasserstein gradient of $\mathcal{F}$. In drifting models, the energy is a divergence to the target distribution, i.e., $\mathcal{F}(\rho) = D(\rho \| \rho_{\mathrm{target}})$, such as KL divergence \cite{deng2026generativemodelingdrifting, han2026one, gretton2026wasserstein} or the Sinkhorn divergence \cite{han2026one}. For reward fine-tuning, the target is the reward-tilted distribution $\rho^r$ in Eq.~\ref{eq:rw_tilted}.

\paragraph{Instability of the forward scheme.}
The forward Euler scheme (and thus forward drifting) guarantees a decrease of the energy only when the energy is smooth and the step size is sufficiently small~\cite{halmos2025implicit, santambrogio2017euclidean}. If $\mathcal{F}$ is $L$-smooth, the forward step in Eq.~\ref{eq:fwd} satisfies~\cite{nesterov2013introductory, salim2020wasserstein}
\begin{equation}
    \mathcal{F}(\rho_{k+1})
    \le \mathcal{F}(\rho_k)
    - h \Big( 1 - \frac{L h}{2} \Big) \int \Vert V_k \Vert^2 \, d\rho_k ,
    \label{eq:descent}
\end{equation}
which guarantees the decrease only for $0 < h < 2/L$. The KL divergence does not satisfy even this smoothness condition due to its entropy term. Hence, the forward scheme does not guarantee the decrease of the energy even for arbitrarily small step sizes, and the energy can in fact increase~\cite{xu2024forward, xu2025forward}. Importantly, the KL divergence is precisely the energy that several forward drifting methods build on~\cite{gretton2026wasserstein,deng2026generativemodelingdrifting}. These methods therefore rely on kernel smoothing of the energy~\cite{xu2025forward} and on small step sizes. However, kernel smoothing blurs the structure of the target distribution below the kernel scale~\cite{silverman2018density}, and a small step size requires many steps, which increases the computational cost and accumulates the per-step errors.

\paragraph{Backward Euler scheme.}
To address this instability, we adopt the backward Euler scheme of the WGF. The backward Euler scheme removes both requirements: it decreases the energy for any step size and without any smoothness of the energy~\cite{cheng2024convergence, jordan1998variational, salim2020wasserstein, santambrogio2017euclidean}. The backward step evaluates the velocity at the \emph{updated} distribution $\rho_{k+1}$ instead of $\rho_k$: 
\begin{equation}
    g_k^{\mathrm{bwd}}(x) = x + h \, V_{k+1}\big(g_k^{\mathrm{bwd}}(x)\big),
    \label{eq:bwd}
\end{equation}
where $\rho_{k+1} = (g_k^{\mathrm{bwd}})_\# \rho_k$. This step is implicit, since $g_k^{\mathrm{bwd}}$ appears on both sides. Its variational formulation is the JKO scheme~\cite{jordan1998variational}, whose minimizer satisfies Eq.~\ref{eq:bwd} as its first-order optimality condition.
\begin{equation}
    \rho_{k+1} = \operatorname*{arg\,min}_{\rho} \; \frac{1}{2h} W_2^2(\rho, \rho_k) + \mathcal{F}(\rho),
    \label{eq:jko}
\end{equation}
where $W_2$ denotes the 2-Wasserstein distance. The JKO scheme satisfies the following stability property, which does not hold for the forward scheme.
\begin{remark}[Stability of the JKO scheme]
For any step size $h > 0$, the JKO iterates satisfy
\begin{equation}
    \mathcal{F}(\rho_{k+1}) + \frac{1}{2h} W_2^2(\rho_{k+1}, \rho_k) \leq \mathcal{F}(\rho_k).
    \label{eq:energy_ineq}
\end{equation}
Thus, the energy decreases at every step for any step size, with no smoothness assumption on $\mathcal{F}$. Moreover, as $h \to 0$, the JKO scheme converge to the solution of the WGF in Eq. \ref{eq:wgf} for a broad class of energy functionals \cite{jordan1998variational,ambrosio2005gradient}
\end{remark}
Motivated by these desirable properties of the JKO scheme, several generative models have been proposed \cite{mokrov2021large,alvarez2021optimizing,bunne2022proximal,fan2021variational}. However, most of them parameterize a separate map $g_k^{\mathrm{bwd}}$ for each step $k$, so generation requires evaluating $g_0^{\mathrm{bwd}}, \dots, g_{K-1}^{\mathrm{bwd}}$ sequentially. To enable one-step generation, S-JKO \cite{choi2024scalable} reparametrizes all stepwise maps into a single generator. However, each JKO step is solved by adversarial training, which is known to be unstable \cite{mescheder2018training}. In Sec.~\ref{subsec:BD}, we propose a method for backward scheme with regression training objective.

\subsection{Backward Drifting}
\label{subsec:BD}
We propose \textbf{\textit{Backward Drifting}}, a reward fine-tuning method that trains a pre-trained one-step generator to follow the backward discretization of the WGF from the pre-trained distribution $\rho_0$ to the reward-tilted distribution $\rho^{r}$. The energy of this WGF is $\mathcal{F}(\rho) = D_{\mathrm{KL}}(\rho \,\|\, \rho^{r})$, and its backward discretization is the JKO trajectory $\{\rho_k\}_{k \geq 0}$ in Eq.~\eqref{eq:jko}. Backward Drifting consists of two components. First, each JKO step is computed as an unbalanced optimal transport (UOT) problem~\cite{chizat2018unbalanced} with a reward cost, which does not require reward gradients. Second, the generator is updated by regression toward the barycentric projection of the transport plan, which realizes the backward Euler step.

\paragraph{JKO step as UOT with a reward cost.}
We compute each JKO step through its equivalence to a UOT problem. Following \citet{choi2024scalable}, a JKO step with an $f$-divergence energy (including KL divergence) is equivalent to a source-fixed UOT (S-UOT) problem, which fixes the source marginal and relaxes the target marginal with the divergence. Specifically, for the JKO step in Eq.~\ref{eq:jko}, the S-UOT problem is 
\begin{equation}
    \pi^\star = \operatorname*{arg\,min}_{\pi \,:\, \pi_0 = \rho_k} \; \frac{1}{2h} \int \|x - y\|^2 \, d\pi(x, y) + D_{\mathrm{KL}}(\pi_1 \,\|\, \rho^{r}), 
\label{eq:suot_rw}
\end{equation}
where $\pi$ is a joint distribution on $\mathbb{R}^d \times \mathbb{R}^d$ and $\pi_0$ and $\pi_1$ denote its source and target marginals. We refer to $\pi^\star$ as the transport plan. Here, its target marginal $\pi^\star_1$ is the updated distribution $\rho_{k+1}$ of the backward Euler step in Eq. \ref{eq:bwd}. Accordingly, the transport plan $\pi^\star$ induces the backward Euler step $g_k^{\mathrm{bwd}}$ from $\rho_k$ to $\rho_{k+1}$.

To avoid sampling from $\rho^{r}$, we move the reward from the divergence into the transport cost. By the definition of $\rho^{r}$ in Eq.~\eqref{eq:rw_tilted}, the divergence term decomposes as
\begin{equation}
    D_{\mathrm{KL}}(\pi_1 \,\|\, \rho^{r}) = D_{\mathrm{KL}}(\pi_1 \,\|\, \rho_0) - \frac{1}{\alpha} \mathbb{E}_{y \sim \pi_1}[r(y)] + \log Z.
    \label{eq:kl_decomp}
\end{equation}
The constant $\log Z$ does not affect the minimizer, and the reward term depends only on the target variable $y$. Hence, it can be merged into the transport cost, We therefore define the \textit{reward cost} as
\begin{equation}
    c_{\mathrm{rw}}(x, y) = \frac{1}{2h} \|x - y\|^2 - \frac{1}{\alpha} r(y).
    \label{eq:crw}
\end{equation}
and rewrite Eq.~\ref{eq:suot_rw} as the equivalent problem 
\begin{equation}
    \pi^\star = \operatorname*{arg\,min}_{\pi \,:\, \pi_0 = \rho_k} \; \int c_{\mathrm{rw}}(x, y) \, d\pi(x, y) + D_{\mathrm{KL}}(\pi_1 \,\|\, \rho_0).
    \label{eq:suot_crw}
\end{equation}
In this form, the target marginal is relaxed toward the reference distribution $\rho_0$ instead of $\rho^{r}$. Thus, solving Eq. \ref{eq:suot_crw} requires only samples from $\rho_0$ and reward evaluations. Neither samples from $\rho^{r}$ nor reward gradients are needed.

\begin{algorithm}[t]
\caption{Backward Drifting (Online)}
\label{alg:bd}
\begin{algorithmic}[1]
\REQUIRE Pre-trained $f_{\theta_0}$, reward $r$, step size $h$, reward scale $\alpha$, JKO steps $K$, inner iterations $T$
\STATE $\theta \leftarrow \theta_0$
\FOR{$k = 0, 1, \dots, K-1$}
    \STATE $\theta_k \leftarrow \theta$
    \FOR{$t = 1, \dots, T$}
        \STATE Sample $\epsilon_i, \epsilon'_j \sim p_\epsilon$
        \STATE $x_i = f_{\theta_k}(\epsilon_i)$, \; $y_j = f_{\theta_k}(\epsilon'_j)$
        \STATE $P \leftarrow \textsc{Unbalanced Sinkhorn}\big(c_{\mathrm{rw}}(x_i, y_j)\big)$ \hfill $\triangleright$ Eq.~\eqref{eq:crw}, \eqref{eq:suot_crw}
        \STATE $\hat{g}_i = \sum_j P_{ij} \, y_j \,/\, \sum_j P_{ij}$
        \STATE $\mathcal{L} = \frac{1}{n} \sum_i \|f_\theta(\epsilon_i) - \hat{g}_i\|^2$
        \STATE Update $\theta$ by a gradient step on $\mathcal{L}$
    \ENDFOR
\ENDFOR
\end{algorithmic}
\end{algorithm}

\paragraph{Backward Drifting Step.}
We update the generator by regression toward the barycentric projection of the transport plan $\pi^\star$. Let $f_k$ denote the generator at step $k$ with $\rho_k = (f_k)_\# p_\epsilon$, where $p_\epsilon$ denotes the input noise distribution. The JKO step moves each sample $x = f_k(\epsilon)$ to $y \sim \pi^\star(\cdot \mid x)$, so that $y \sim \rho_{k+1}$. To realize this update with a one-step generator, we regress $f_\theta(\epsilon)$ onto the transported sample $y$. This objective decomposes as
\begin{multline}
    \mathbb{E}_{\epsilon \sim p_\epsilon,\; y \sim \pi^\star(\cdot \mid x)} \big\| f_\theta(\epsilon) - y \big\|^2
    = \mathcal{L}_k(\theta) + C, \\
    \textrm{with} \quad x = \mathrm{sg}(f_{\theta_k}(\epsilon)),
    \label{eq:plan_regression}
\end{multline}
where $C = \mathbb{E}_{\pi^\star} \| y - g_k(x) \|^2$ does not depend on $\theta$, and
\begin{align}
    g_k(x) &= \mathbb{E}_{y \sim \pi^\star(\cdot \mid x)}[y],
    \label{eq:stepwise_map} \\
    \mathcal{L}_k(\theta) &= \mathbb{E}_{\epsilon \sim p_\epsilon} \big\| f_\theta(\epsilon) - g_k\big(\mathrm{sg}(f_{\theta_k}(\epsilon))\big) \big\|^2.
    \label{eq:update}
\end{align}
Thus, regression onto samples of the plan is equivalent, up to a constant, to regression onto its barycentric projection $g_k$. We minimize $\mathcal{L}_k$, since it removes the sampling variance of $y$. Here, $\mathrm{sg}(\cdot)$ denotes stop-gradient. As in \citet{han2026one}, the minimizer of $\mathcal{L}_k$ is the incremental update:
\begin{equation}
    f_{k+1} = g_k \circ f_k,
    \label{eq:incremental_update}
\end{equation}

In summary, forward and backward drifting share the same regression objective and differ only in the target: the forward step $g_k^{\mathrm{fwd}}$ in Eq.~\eqref{eq:fwd} or the barycentric projection $g_k$ of the JKO step. For each step $k$, we obtain $\theta_{k+1}$ by minimizing $\mathcal{L}_k$ with $T$ inner gradient steps from $\theta_k$.

\paragraph{Discussion on Stability.}
We analyze two properties of Backward Drifting.  First, the target distribution $\rho^{r}$ is a fixed point of Backward Drifting.

\begin{proposition}[Fixed point of Backward Drifting]\label{prop:fixed_alg}
Let $g_k$ be the stepwise map of Backward Drifting in Eq.~\eqref{eq:stepwise_map}. If $\rho_k = \rho^{r}$, then $g_k(x) = x$ for $\rho^{r}$-almost every $x$.
\end{proposition}
By Proposition~\ref{prop:fixed_alg}, the regression target in Eq. \ref{eq:update} equals the current sample once the generated distribution reaches $\rho^{r}$. Hence, the generator is unchanged for any step size $h$. Second, the reward objective improves at every step along the trajectory toward $\rho^{r}$.


\begin{proposition}[Stable reward improvement]\label{prop:reward}
Suppose that $r$ is bounded and define the KL-regularized reward objective
\begin{equation}
    \mathcal{R}_\alpha(\rho) = \mathbb{E}_{\rho}[r] - \alpha \, D_{\mathrm{KL}}(\rho \,\|\, \rho_0).
    \label{eq:reg_reward}
\end{equation}
Let $\{\rho_k\}_{k \geq 0}$ be the iterates of Backward Drifting, i.e., $\rho_{k+1} = (g_k)_\# \rho_k$ with $g_k$ in Eq.~\eqref{eq:stepwise_map}. For any step size $h > 0$, assume that a minimizer $\pi^\star$ of Eq.~\eqref{eq:suot_crw} exists at each step and is induced by a transport map. Then, for all $k \geq 0$,
\begin{equation}
    \mathcal{R}_\alpha(\rho_{k+1}) \geq \mathcal{R}_\alpha(\rho_k) + \frac{\alpha}{2h} \, \mathbb{E}_{x \sim \rho_k} \|g_k(x) - x\|^2.
    \label{eq:reward_bound}
\end{equation}
\end{proposition}

The objective $\mathcal{R}_\alpha$ balances the reward against the deviation from the reference distribution $\rho_0$. Its unique maximizer is the reward-tilted distribution $\rho^{r}$. Proposition~\ref{prop:reward} shows that $\mathcal{R}_\alpha$ increases at every step for any step size. The proofs are provided in the appendix.

\paragraph{Offline and online variants.}
Backward Drifting has two variants, which differ in the distribution toward which the target marginal is relaxed. The \textbf{\textit{offline}} variant solves Eq.~\eqref{eq:suot_crw} as is: the target marginal is relaxed toward the \textit{initial} pre-trained distribution $\rho_0$, and the target samples are drawn from the initial pre-trained generator as $y_j = f_{\theta_0}(\epsilon'_j)$. This variant follows the JKO trajectory toward the fixed target $\rho^{r}$, and Propositions~\ref{prop:fixed_alg} and~\ref{prop:reward} apply to it.

\begin{figure*}[t]
  \centering
  \setlength{\tabcolsep}{0pt}
  \renewcommand{\arraystretch}{0}
  \newcommand{\imw}{0.13\textwidth}  
  \newcommand{\rowname}[1]{\rotatebox[origin=c]{90}{\small\textbf{#1}}\hspace{3pt}}
  \newcommand{\colname}[1]{\parbox[b]{\imw}{\centering\scriptsize\itshape #1\par\vspace{3pt}}}
  \newcommand{\im}[1]{\raisebox{-0.5\height}{\includegraphics[width=\imw]{fig/image_sana/geneval/#1}}}
  \begin{tabular}{ccccccc}
      & \colname{a photo of a red train and a purple bear}
      & \colname{a photo of three books}
      & \colname{a photo of four donuts}
      & \colname{a photo of a tennis racket right of a spoon}
      & \colname{a photo of a zebra right of a bed}
      & \colname{a photo of a stop sign and a fork} \\
    \rowname{SANA Sprint}
      & \im{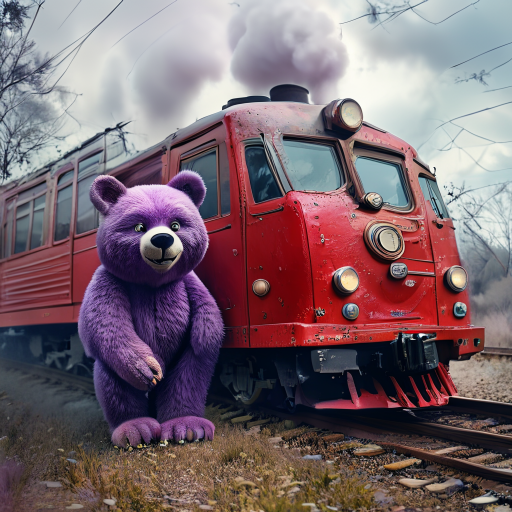} & \im{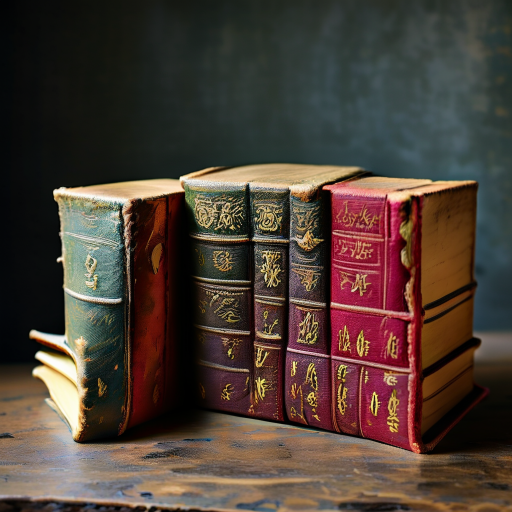} & \im{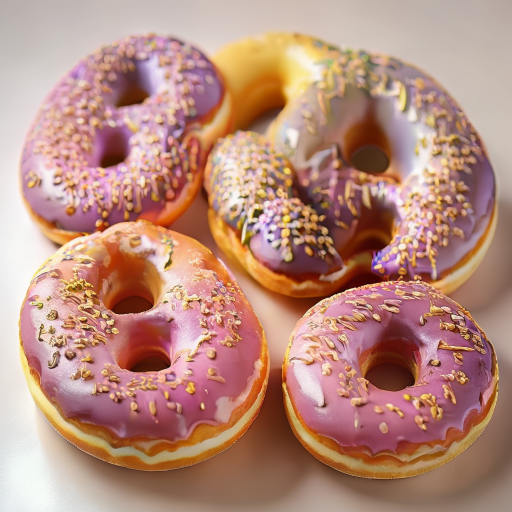} & \im{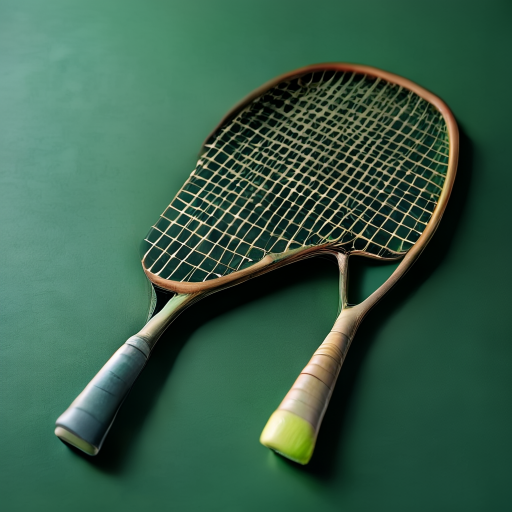} & \im{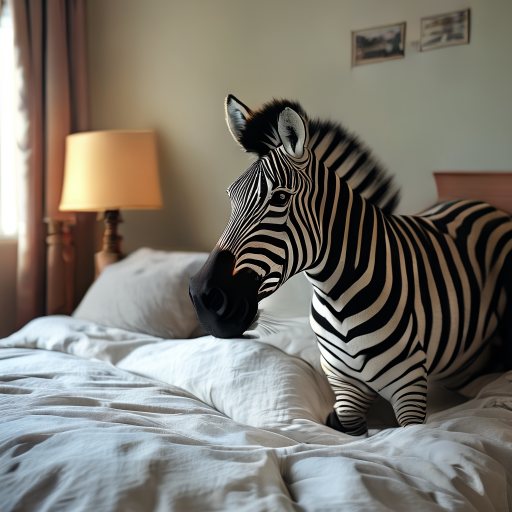} & \im{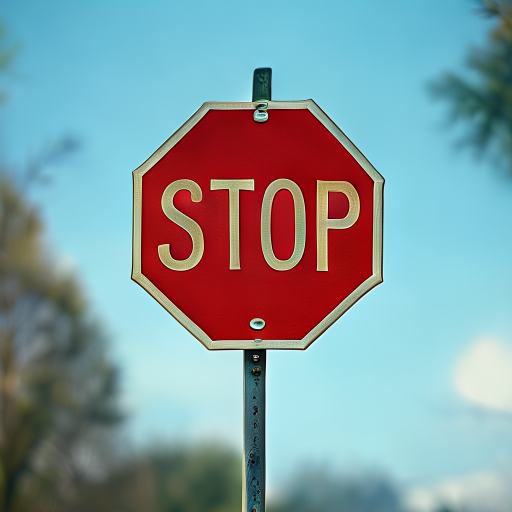} \\
    \rowname{RWTD}
      & \im{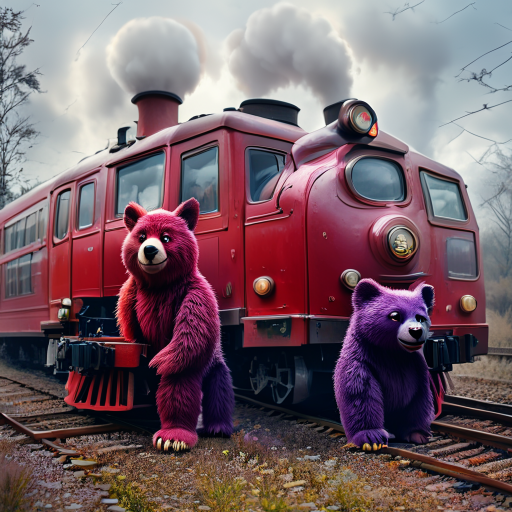} & \im{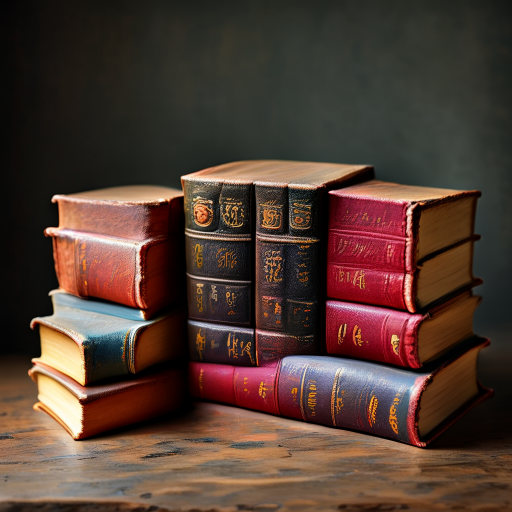} & \im{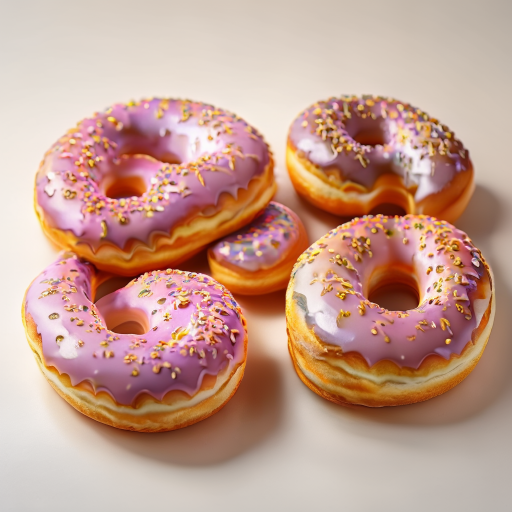} & \im{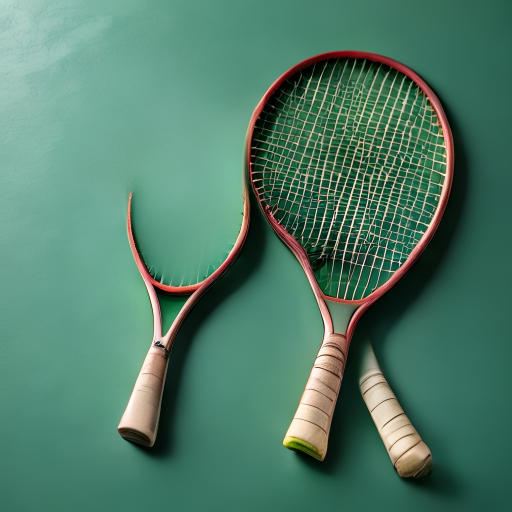} & \im{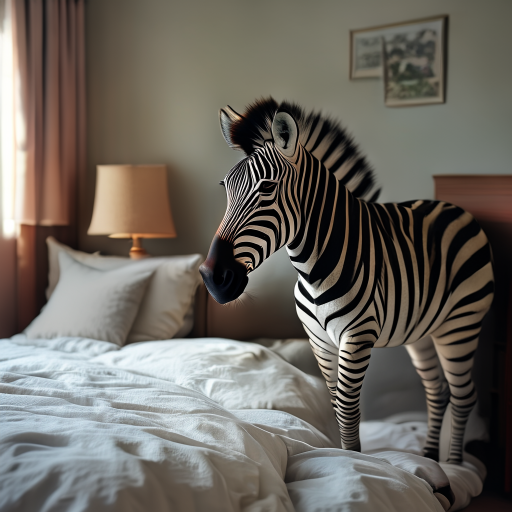} & \im{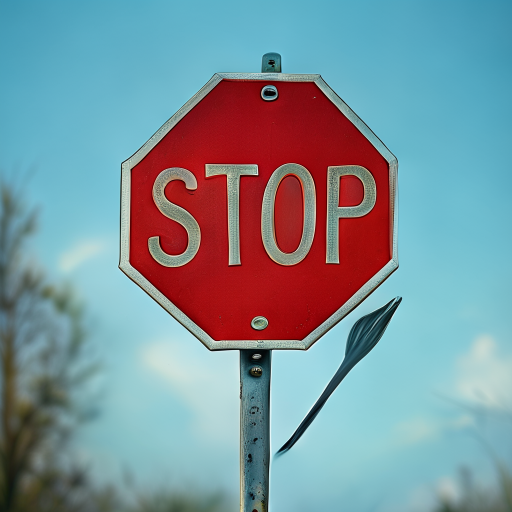} \\
    \rowname{Ours}
      & \im{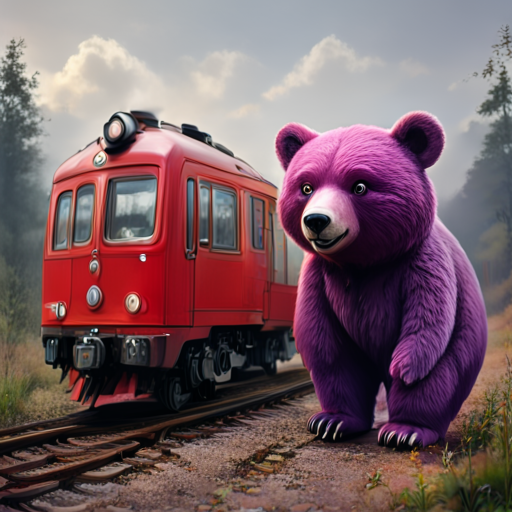} & \im{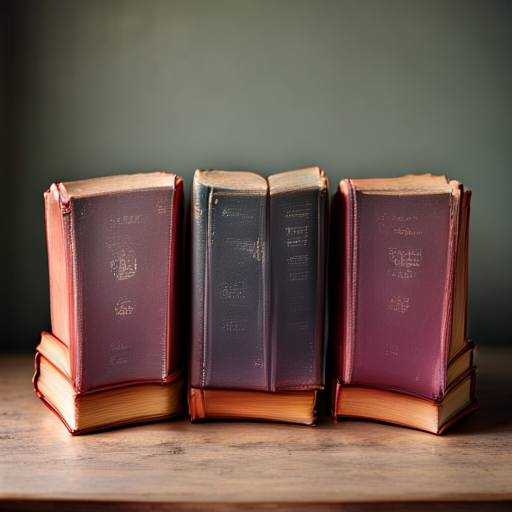} & \im{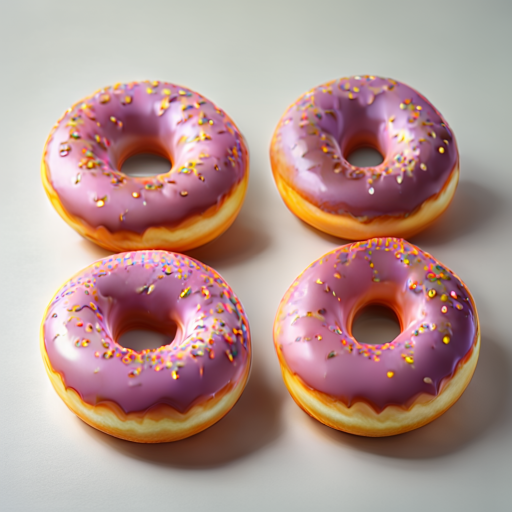} & \im{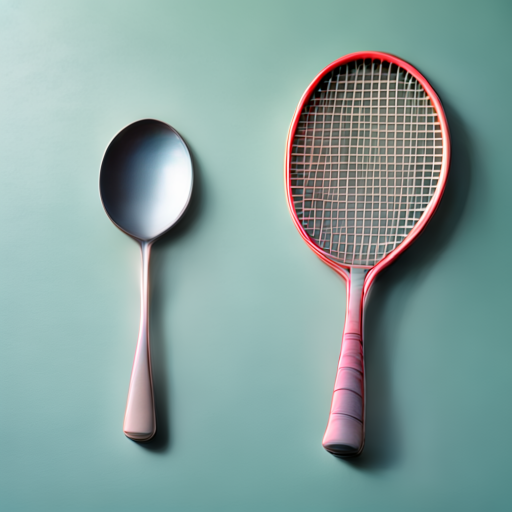} & \im{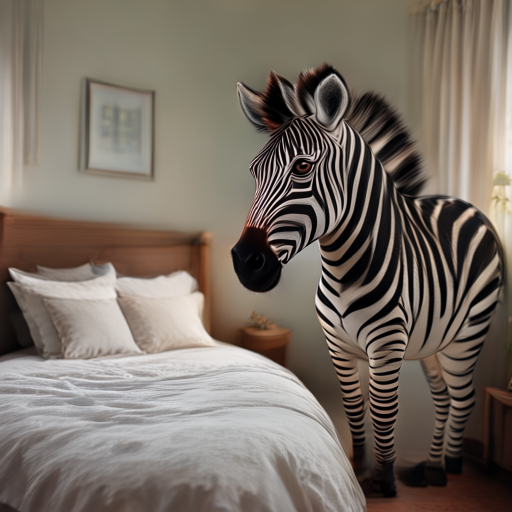} & \im{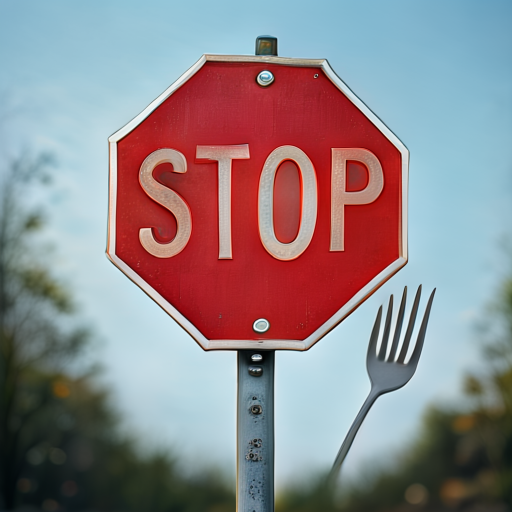} \\
  \end{tabular}
  \caption{\textbf{Qualitative comparison of samples generated by models post-trained with GenEval as a target reward.} For each prompt, all models generate from the same random seed. SANA-Sprint \cite{chen2025sana} and RWTD \cite{wang2026aligning} often generate a wrong number of objects or fail to generate all objects in the prompt. Backward Drifting generates the correct number of objects and satisfies the spatial relation.}
  \label{fig:sample_geneval}
  \vspace{-6pt}
\end{figure*}

Following common practice in reward fine-tuning~\cite{black2024training,fan2025online,jiang2026drifting}, the \textbf{\textit{online}} variant replaces $D_{\mathrm{KL}}(\pi_1 \,\|\, \rho_0)$ with $D_{\mathrm{KL}}(\pi_1 \,\|\, \rho_k)$ and draws the target samples from the \textit{current} generator as $y_j = f_{\theta_k}(\epsilon'_j)$. By the same decomposition as in Eq.~\eqref{eq:kl_decomp}, each online step is a JKO step toward the tilt of the \emph{current} distribution:
\begin{equation}
    \rho_{k+1} = \operatorname*{arg\,min}_{\rho} \; \frac{1}{2h} W_2^2(\rho, \rho_k) + D_{\mathrm{KL}}(\rho \,\|\, \rho_k^{r}), 
    \label{eq:online_jko}
\end{equation}
where $\rho_k^{r} \propto \exp\!\left(\frac{r}{\alpha}\right) \rho_k$. 
Thus, the target is re-tilted by the reward at every step, and the reward tilt accumulates along the trajectory. This yields stronger reward alignment than the offline variant, consistent with previous observations on online training~\cite{tang2024understanding,fan2025online}. The backward scheme remains stable in this setting: for any step size $h > 0$, the expected reward increases at every step,
\begin{equation}
    \mathbb{E}_{\rho_{k+1}}[r] \geq \mathbb{E}_{\rho_k}[r] + \alpha \, D_{\mathrm{KL}}(\rho_{k+1} \,\|\, \rho_k) + \frac{\alpha}{2h} W_2^2(\rho_{k+1}, \rho_k).
    \label{eq:online_reward}
\end{equation}
In exchange, $\rho^{r}$ is no longer a fixed point, and the deviation from $\rho_0$ is controlled by the step size $h$ and the number of steps $K$ instead of the KL regularization toward $\rho_0$. We use the online variant in our image experiments and compare the two variants in Table~\ref{tab:ablation_online_offline}.

\paragraph{Algorithm.}
We now present our training algorithm (Algorithm~\ref{alg:bd}). In practice, Eq.~\ref{eq:suot_crw} is solved on mini-batches. At each step, we draw source samples $\{x_i\}_{i=1}^{n}$ from the current generator and target samples $\{y_j\}_{j=1}^{m}$ from the pre-trained generator. The transport plan $P \in \mathbb{R}_{+}^{n \times m}$ is approximated by the Sinkhorn \cite{cuturi2013sinkhorn} with the cost matrix $C_{ij} = c_{\mathrm{rw}}(x_i, y_j)$. The stepwise transport map in Eq.~\ref{eq:stepwise_map} is then estimated by the barycentric projection:
\begin{equation}
    \hat{g}_k(x_i) = \frac{\sum_{j} P_{ij} \, y_j}{\sum_{j} P_{ij}}.
    \label{eq:barycentric}
\end{equation}
The generator is updated by a gradient step on Eq. \ref{eq:update} with $g_k$ replaced by $\hat{g}_k$. Note that our method only evaluates the reward on the generated samples $y_j$ and requires no reward gradient.


\section{Related work}
\label{sec:related}

\paragraph{Forward and backward discretization of WGFs.}
WGF-based generative methods can be classified by their time discretization schemes. Forward drifting \cite{deng2026generativemodelingdrifting,gretton2026wasserstein,han2026one,cao2026gradient} trains the one-step generator by regression toward samples shifted by a forward Euler step. However, the forward Euler scheme is stable only for a sufficiently small step size and does not guarantee the decrease of the energy \cite{halmos2025implicit}. Moreover, the forward Euler scheme can fail to converge even with a sufficiently small step size \cite{xu2025forward}.

Backward methods are based on the JKO scheme \cite{jordan1998variational}, which is the backward Euler discretization of the WGF. In contrast to the forward Euler scheme, the JKO scheme decreases the energy for any step size and does not require the energy to be smooth~\cite{cheng2024convergence, jordan1998variational, salim2020wasserstein, santambrogio2017euclidean}. \citet{choi2024scalable} propose S-JKO, a one-step generator based on the JKO scheme. S-JKO reparametrizes the transport maps of all JKO steps into a single generator. However, the generator is updated at each JKO step by adversarial training, which is known to be unstable and sensitive to hyperparameters \cite{mescheder2018training}.
To address these limitations, we propose Backward Drifting, a backward method that trains the generator with regression targets as in drifting models.

\begin{figure*}[t!]
  \centering
  \begin{subfigure}[c]{0.22\textwidth}
    \centering
    \includesvg[height=5.2cm]{fig/2d/stab2d_phase_main}
    \label{fig:stab2d_phase}
  \end{subfigure}
  \hfill
  \begin{subfigure}[c]{0.28\textwidth}
      \centering
      \includesvg[height=5.2cm]{fig/2d/stab2d_energy_traj}
      \label{fig:stab2d_energy_traj}
  \end{subfigure}
  \hfill
  \begin{subfigure}[c]{0.48\textwidth}
    \centering
    \includegraphics[height=5.2cm]{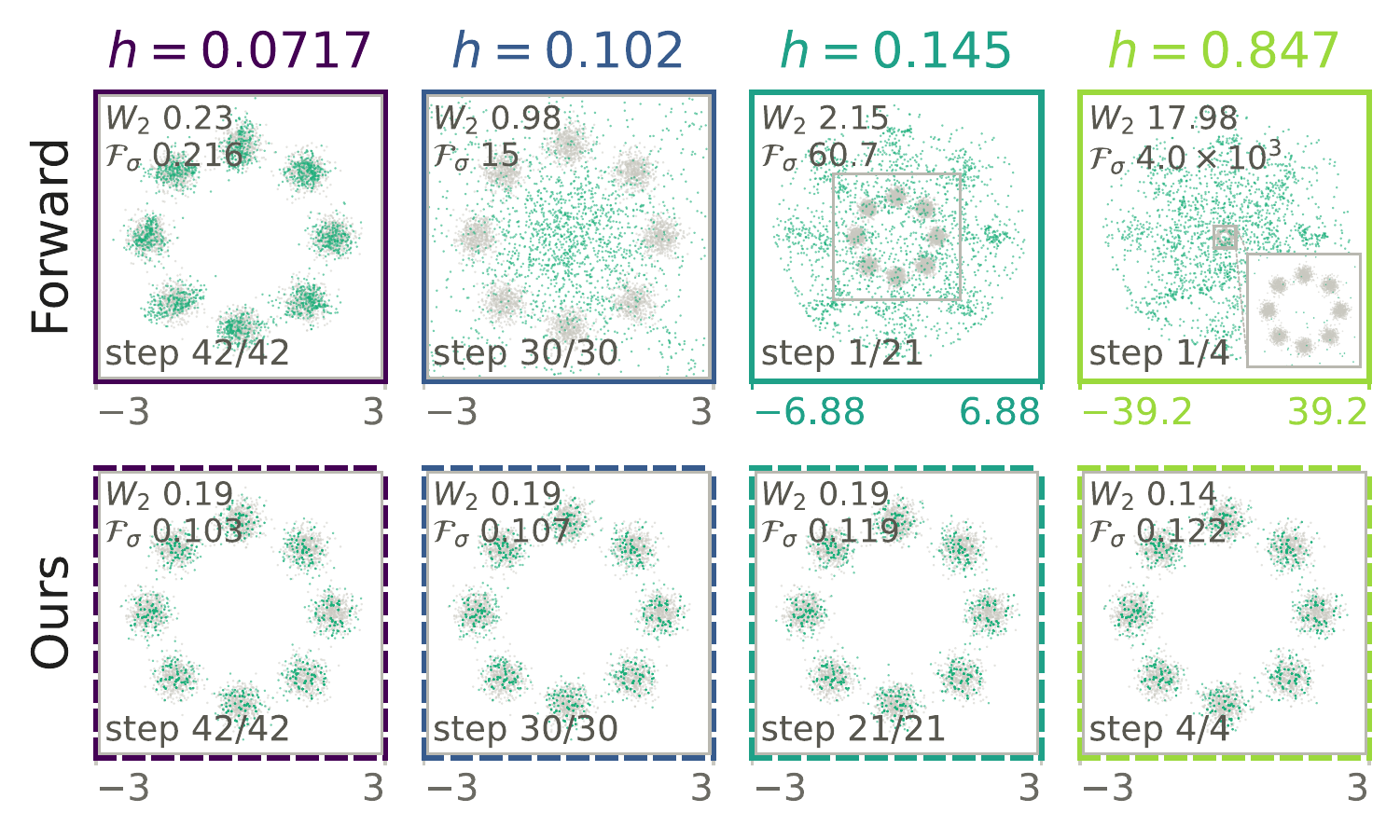}
    \label{fig:stab2d_samples}
  \end{subfigure}
  \vspace{-0.6cm}
  \caption{\textbf{Forward vs.\ backward particle simulation on a 2D reward-tilted target.}
    \textbf{(Left)} Energy map $\mathcal{F}_{\sigma}(\rho_K)$ over step size $h$ and temperature $\alpha$.
    \textbf{(Middle)} Energy trajectory $\mathcal{F}_{\sigma}(\rho_k)$ at $\alpha=0.1$.
    \textbf{(Right)} Target $\rho^r$ (grey) and simulated particles $\rho_{k}$ (green) at $\alpha=0.1$ and step $k/K$.
  }
  \label{fig:stab2d}
  \vspace{-6pt}
\end{figure*}

\paragraph{Reward Fine-tuning for one-step generators.}
Despite the efficiency of one-step generators, their reward fine-tuning remains relatively unexplored. Denoising trajectories and tractable likelihoods are generally unavailable in these models. To overcome this limitation, reward fine-tuning methods for one-step generators have recently been proposed \cite{wang2026aligning,jiang2026drifting,hwang2026reward,lee2026aligning}. DrPO \cite{jiang2026drifting} shifts the generated samples along a rank-based drifting field. However, the evolution trajectory and the fixed point of this field are not characterized. RWTD \cite{wang2026aligning} shifts the generated samples toward a reward-weighted target via optimal transport. For training stability, RWTD relies on a partial transport step. \citet{hwang2026reward} fine-tune the generator along the JKO scheme toward the reward-tilted distribution. As in S-JKO \cite{choi2024scalable}, each JKO step requires adversarial training. FAV \cite{lee2026aligning} shifts the generated samples by Stein variational gradient descent \cite{liu2016stein}. This method requires a differentiable reward.
In contrast, our method follows the WGF trajectory with regression training, requiring neither adversarial training nor reward gradients, and remains stable across step sizes.

\section{Experiment}
\label{sec:experiment}

\begin{itemize}
    \item In Section~\ref{subsec:exp_2d}, we compare the stability of the forward and backward methods on a 2D reward-tilted target.
    \item In Section~\ref{subsec:exp_image}, we evaluate our method on reward fine-tuning of one-step image generators. 
\end{itemize}

\subsection{Stability Analysis on 2D Synthetic Data}\label{subsec:exp_2d}
We evaluate whether the backward scheme is more stable than the forward scheme by comparing the two on the WGF of the KL divergence across various step sizes $h$ and levels of smoothness of the energy. The backward method decreases the energy in every setting, while the forward method diverges once the step size exceeds a threshold.

\paragraph{Experimental Setup.}
The target distribution is a 2D reward-tilted distribution $\rho^r(x) \propto \exp{ \left( r(x)/\alpha \right)} \, \mathcal{N}(x|0,I)$ with the 8-Gaussian reward $r(x)=\log\big[ \frac{1}{8}\sum_{\ell=1}^{8}\mathcal{N}(x|$ $c_\ell,\sigma_m^2 I) \big]$. The reward scale $\alpha$ controls the smoothness of the energy $\mathcal{F}(\rho) = D_{\mathrm{KL}}(\rho \,\|\, \rho^r)$: a smaller $\alpha$ yields a sharper target and thus a larger smoothness constant $L$. Both methods discretize the same WGF in Eq.~\eqref{eq:wgf} over the same flow time $Kh=3$, starting from $\rho_0=\mathcal{N}(0,I)$. The forward method is the forward Euler step of the KL variant of W-Flow~\citep{han2026one}, and the backward method solves each JKO step as the S-UOT problem in Eq.~\eqref{eq:suot_crw}. To isolate the effect of the discretization, we simulate $N=2048$ particles directly with each update rule, without training a generator. We report the estimated energy $\mathcal{F}_\sigma$ and compare each step size with the predicted stability limit of the forward scheme, $h_{\max} = 2/L$ (See Appendix for implementation details).


\paragraph{Results.}

\cref{fig:stab2d} shows that the backward method remains stable across all step sizes and reward scales, whereas the forward method is stable only below $h_{\max}$. The left panel compares the final energy $\mathcal{F}_\sigma(\rho_K)$ over $h$ and $\alpha$. As $\alpha$ decreases, $h_{\max}$ shrinks. Accordingly, the forward method decreases the energy below its initial value $\mathcal{F}_\sigma(\rho_0)$ only for small $h$, and in every row $\mathcal{F}_\sigma(\rho_K)$ exceeds $\mathcal{F}_\sigma(\rho_0)$ as $h$ approaches the $h_{\max}$ line. In contrast, the backward method stays below $\mathcal{F}_\sigma(\rho_0)$ in every cell.

The middle panel of \cref{fig:stab2d} shows the energy trajectory $\mathcal{F}_\sigma(\rho_k)$ at $\alpha=0.1$. Above the predicted $h_{\max}$, the energy of the forward method either blows up ($h=0.145$ and $h=0.847$) or oscillates ($h=0.102$) without falling below its initial value $\mathcal{F}_\sigma(\rho_0)$. Even below $h_{\max}$, it ($h=0.0717$) does not decrease monotonically and settles above the level reached by the backward method. In contrast, our backward method decreases the energy almost monotonically for every $h$, up to small fluctuations from finite sampling.

The right panel shows the particles and their 2-Wasserstein distance $W_2(\rho_k,\rho^r)$ to the target at $\alpha=0.1$. At $h=0.072$, both methods recover the eight modes ($W_2=0.23$ for forward and $0.19$ for Ours). At $h=0.10$, just above $h_{\max}$, the forward run remain bounded but unstable: its particles oscillate strongly between the modes and remain spread away from them ($W_2=0.98$). At $h=0.15$ and $h=0.85$, it diverges at the first step ($W_2=2.15$ and $17.98$). In contrast, the backward particles stay close to $\rho^r$ with $W_2\leq0.19$ at every step size.

\subsection{Reward Fine-tuning of One-Step Image Generators}\label{subsec:exp_image}
We evaluate our methods on reward fine-tuning of one-step generators at three image scales: ImageNet $256\times256$, $512\times512$ SD-Turbo, and $1024\times1024$ SANA-Sprint. Our method achieves state-of-the-art GenEval \cite{ghosh2023geneval} fine-tuning performance on SANA-Sprint \cite{chen2025sana} and competitive performance among gradient-free methods on the other rewards.

\paragraph{Experimental Setup.}
On ImageNet 256$\times$256 \cite{5206848}, we use MeanFlow \cite{geng2026mean} as the base one-step generation model. we use JPEG compressibility \cite{black2024training} as non-differentiable target reward and CLIP-red as differentiable target reward. To measure fidelity, we report the Aesthetic Score (AES) \cite{schuhmann2022aesthetic} and FID \cite{heusel2017gans}. Following \citet{hwang2026reward}, we compare with DPO \cite{rafailov2023direct} and RJKO.

For text-to-image generation, our experiments are based on two one-step models: SD-Turbo \cite{sauer2024adversarial} (512$\times$512) and SANA-Sprint 1.6B \cite{chen2025sana} (1024$\times$1024). the target reward for the GenEval task is the GenEval score \cite{ghosh2023geneval}, which measures the compositional correctness of generated images. For human preference alignment tasks, we use PickScore \cite{kirstain2023pick} and HPSv2 \cite{wu2023human}, which are CLIP-based models trained on large-scale human preference data. Additionally, we report held-out rewards, i.e., rewards that are not used as the target reward during training. These include the Aesthetic Score (AES) \cite{schuhmann2022aesthetic}, ImageReward (IR) \cite{xu2023imagereward}, and the other of PickScore and HPSv2. Following DrPO \cite{jiang2026drifting}, we compare with one-step fine-tuning baselines: gradient-based (DRaFT \cite{clark2024directly}, VGG-Flow$_{\text{1-step}}$ \cite{liu2026value}) and gradient-free (DPO$_{\text{1-step}}$ \cite{rafailov2023direct}, PSO \cite{wallace2024diffusion}, GRPO$_{\text{1-step}}$ \cite{shao2024deepseekmath}, DrPO\cite{jiang2026drifting}, RJKO \cite{hwang2026reward}, RWTD \cite{wang2026aligning}) methods.

\begin{table}[t]
\centering
\caption{\textbf{Quantitative comparison on MeanFlow ($256\times256$, ImageNet) \cite{geng2026mean} post-trained with compressibility or CLIP-red.}}
\footnotesize
\setlength{\tabcolsep}{6pt}
\begin{tabular}{llccc}
\toprule
Reward & Method & Rwd. (target) $\uparrow$ & Aes. $\uparrow$ & FID $\downarrow$ \\
\midrule
\rowcolor{secgray}
\cellcolor{white} & \multicolumn{4}{l}{\textbf{Base model}} \\
 & MeanFlow \cite{geng2026mean} & $-30.98$ & 4.67 & 3.41 \\
\rowcolor{secgray}
\cellcolor{white} & \multicolumn{4}{l}{\textbf{Gradient-free}} \\
 & DPO \cite{rafailov2023direct} & $-18.01$ & 4.32 & 45.18 \\
 & RJKO \cite{hwang2026reward} & $-19.20$ & 4.55 & 38.92 \\
\rowcolor{oursblue}
\cellcolor{white}\multirow{-6}{*}{Comp.} & \textbf{Ours} & \textbf{$-$14.49} & \textbf{4.73} & \textbf{29.67} \\
\midrule
\rowcolor{secgray}
\cellcolor{white} & \multicolumn{4}{l}{\textbf{Base model}} \\
 & MeanFlow \cite{geng2026mean} & 12.83 & 4.67 & 3.41 \\
\rowcolor{secgray}
\cellcolor{white} & \multicolumn{4}{l}{\textbf{Gradient-free}} \\
 & DPO \cite{rafailov2023direct} & 16.01 & 4.34 & \textbf{30.51} \\
 & RJKO \cite{hwang2026reward} & 18.02 & \textbf{4.61} & 59.68 \\
\rowcolor{oursblue}
\cellcolor{white}\multirow{-6}{*}{CLIP-red} & \textbf{Ours} & \textbf{19.13} & 4.54 & 32.27 \\
\bottomrule
\end{tabular}
\label{tab:comp_clipred}
\vspace{-6pt}
\end{table}

\paragraph{Results on ImageNet \boldmath$256\times256$.}
On ImageNet $256\times256$ \cite{5206848}, we post-train MeanFlow \cite{geng2026mean} with two target rewards: the non-differentiable Compressibility and the differentiable CLIP-red \cite{radford2021learning}. In Table~\ref{tab:comp_clipred}, our method achieves the best target reward on both tasks ($-14.49$ and 19.13). 
We measure fidelity by the aesthetic score (AES)~\cite{schuhmann2022aesthetic}, a reward-independent measure of image quality. Our AES remains close to that of the base model on both tasks ($4.73$ and $4.54$ vs.\ $4.67$), whereas DPO lowers it to $4.32$ and $4.34$. We also report FID~\cite{heusel2017gans} as the deviation from the pre-trained distribution. FID increases for all post-trained models, since the reward-tilted distribution differs from the ImageNet distribution, and our method remains comparable to the other methods.

\begin{table}[t]
\centering
\caption{\textbf{Quantitative comparison on SD-Turbo (512$\times$512) \cite{sauer2024adversarial} post-trained with PickScore or HPSv2.} All metrics are evaluated on the Pick-a-Pic v2 test set.
Bold and underlined values denote the best and second-best among gradient-free methods. $\dagger$ denotes the target reward. 
}
\label{tab:pickapic_merged}
\small
\setlength{\tabcolsep}{2pt}
\renewcommand{\arraystretch}{1.05}
\resizebox{\columnwidth}{!}{%
\begin{tabular}{@{}l cccc @{\hspace{5pt}} cccc@{}}
\toprule
 & \multicolumn{4}{c}{\textbf{PickScore}$^{\dagger}$}
 & \multicolumn{4}{c}{\textbf{HPSv2}$^{\dagger}$} \\
\cmidrule(lr){2-5} \cmidrule(lr){6-9}
Method
 & PS$\uparrow$ & HPSv2$\uparrow$ & IR$\uparrow$ & AES$\uparrow$
 & PS$\uparrow$ & HPSv2$\uparrow$ & IR$\uparrow$ & AES$\uparrow$ \\
\midrule
\rowcolor{secgray}
\multicolumn{9}{l}{\textbf{Base model}} \\
SD-Turbo \cite{sauer2024adversarial}
 & 21.80 & 27.26 & 5.55 & 6.04
 & 21.80 & 27.26 & 5.55 & 6.04 \\
\rowcolor{secgray}
\multicolumn{9}{l}{\textbf{Gradient-based}} \\
DRaFT \cite{clark2024directly}
 & 23.56 & 27.72 & 9.69 & 6.66
 & 22.02 & 30.13 & 9.73 & 6.10 \\
VGG-Flow\textsubscript{1-step} \cite{liu2026value}
 & 23.02 & 27.77 & 7.06 & 6.35
 & 22.10 & 30.38 & 8.99 & 6.07 \\
\rowcolor{secgray}
\multicolumn{9}{l}{\textbf{Gradient-free}} \\
DPO \textsubscript{1-step} \cite{rafailov2023direct}
 & \textbf{22.68} & 27.66 & 7.45 & 6.21
 & 21.14 & \underline{28.80} & \underline{9.94} & 5.66 \\
PSO \cite{wallace2024diffusion}
 & 21.78 & 27.31 & 5.57 & 6.04
 & 21.78 & 27.31 & 5.58 & \underline{6.04} \\
GRPO\textsubscript{1-step} \cite{shao2024deepseekmath}
 & 21.83 & 27.30 & 5.70 & 6.05
 & \underline{21.80} & 27.42 & 5.88 & \underline{6.04} \\
DrPO \cite{jiang2026drifting}
 & 21.85 & 27.32 & 5.62 & 6.03
 & 21.74 & 27.80 & 6.39 & 5.99 \\
RWTD \cite{wang2026aligning}
 & 22.28 & \underline{28.04} & \underline{9.51} & \textbf{6.27}
 & 21.75 & 27.97 & 9.80 & 6.02 \\
RJKO \cite{hwang2026reward}
 & \underline{22.60} & 27.67 & 7.67 & \underline{6.26}
 & 21.76 & \textbf{28.97} & 8.78 & 6.00 \\
\rowcolor{oursblue}
\textbf{Ours}
 & 22.36 & \textbf{28.15} & \textbf{10.23} & 6.22
 & \textbf{22.08} & 28.49 & \textbf{10.00} & \textbf{6.11} \\
\bottomrule
\end{tabular}%
}
\vspace{-6pt}
\end{table}

\paragraph{Results on SD-Turbo at \boldmath$512\times512$.}
For $512\times512$ text-to-image generation, we post-train SD-Turbo \cite{sauer2024adversarial} with PickScore \cite{kirstain2023pick} and HPSv2 \cite{wu2023human} as target rewards and evaluate on the Pick-a-Pic test set \cite{kirstain2023pick}. As shown in Table~\ref{tab:pickapic_merged}, our method improves the target reward in both settings (21.80 to 22.36 for PickScore and 27.26 to 28.49 for HPSv2). It also improves every held-out reward over the base model. With PickScore as the target reward, our method achieves the best held-out rewards in HPSv2 and ImageReward among gradient-free methods. With HPSv2 as the target reward, our method achieves the best held-out rewards in PickScore, ImageReward, and aesthetic score among gradient-free methods. DPO and RJKO achieve higher target rewards than our method. However, DPO lowers the held-out PickScore (21.80 to 21.14) and aesthetic score (6.04 to 5.66) when post-trained with HPSv2.

\begin{table}[t]
\centering
\caption{\textbf{Quantitative comparison on SANA-Sprint 1.6B (1024$\times$1024) \cite{chen2025sana} post-trained with GenEval.} $\dagger$: FAV uses zeroth-order gradient estimation. Pos., Cnt., and Attr. denote position, counting, and color attribution, respectively.}
\label{tab:geneval_sana}
\footnotesize
\setlength{\tabcolsep}{2.2pt}
\begin{tabular}{@{}lcccccccc@{}}
\toprule
Method & NFE & Overall & Pos. & Cnt. & Attr. & Single & Colors & Two \\
\midrule
\rowcolor{secgray}
\multicolumn{9}{l}{\textbf{Multi-step models}} \\
FLUX.1 Dev \cite{flux2024}       & 50 & 0.66 & 0.22 & 0.74 & 0.45 & 0.98 & 0.79 & 0.81 \\
Playground v3 \cite{liu2024playground}     & -- & 0.76 & 0.50 & 0.72 & 0.54 & 0.99 & 0.82 & 0.95 \\
SD3.5-L \cite{esser2024scaling}           & 50 & 0.71 & 0.47 & 0.73 & 0.34 & 0.98 & 0.83 & 0.89 \\
SANA-Sprint  \cite{chen2025sana}      & 4  & 0.75 & 0.57 & 0.59 & 0.54 & 1.00 & 0.91 & 0.90 \\
\rowcolor{secgray}
\multicolumn{9}{l}{\textbf{Base model}} \\
SANA-Sprint   \cite{chen2025sana}     & 1  & 0.73 & 0.54 & 0.59 & 0.51 & 0.99 & 0.89 & 0.88 \\
\rowcolor{secgray}
\multicolumn{9}{l}{\textbf{Gradient-based}} \\
FAV$^\dagger$  \cite{lee2026aligning}    & 1  & 0.73 & 0.53 & 0.60 & 0.50 & 0.99 & 0.89 & 0.89 \\
\rowcolor{secgray}
\multicolumn{9}{l}{\textbf{Gradient-free}} \\
DrPO \cite{jiang2026drifting}              & 1  & 0.75 & 0.59 & 0.59 & 0.54 & 0.99 & \textbf{0.90} & 0.91 \\
RWTD \cite{wang2026aligning}  & 1  & 0.80 & 0.73 & 0.61 & 0.60 & \textbf{1.00} & \textbf{0.90} & \textbf{0.95} \\ 
\rowcolor{oursblue}
\textbf{Ours} & 1 & \textbf{0.86} & \textbf{0.86} & \textbf{0.79} & \textbf{0.68} & \textbf{1.00} & 0.88 & 0.93 \\ 
\bottomrule
\end{tabular}
\vspace{-6pt}
\end{table}

\begin{table}[t]
\centering
\caption{\textbf{Quantitative comparison on SANA-Sprint 1.6B (1024$\times$1024) \cite{chen2025sana} post-trained with HPSv2.} All metrics except GenEval are evaluated on PartiPrompts. GenEval measures generalization performance.}
\label{tab:partiprompt_hpsv2}
\footnotesize
\setlength{\tabcolsep}{2pt}
\begin{tabular}{lcccccc}
\toprule
 & HPSv2$\uparrow$ & & & & & GenEval$\uparrow$ \\
Method & (target) & PS$\uparrow$ & IR$\uparrow$ & CLIP$\uparrow$ & Aes.$\uparrow$ & (OOD) \\
\midrule
\rowcolor{secgray}\multicolumn{7}{l}{\textbf{Base model}} \\
SANA-Sprint \cite{chen2025sana} & 30.31 & 22.75 & 1.15 & 27.53 & 6.57 & 0.73 \\
\rowcolor{secgray}\multicolumn{7}{l}{\textbf{Gradient-based}} \\
DRaFT \cite{clark2024directly} & 37.02 & 22.76 & 1.31 & 25.73 & 7.25 & 0.62 \\
FAV \cite{lee2026aligning} & 35.74 & 22.93 & 1.32 & 27.18 & 6.95 & 0.72 \\
\rowcolor{secgray}\multicolumn{7}{l}{\textbf{Gradient-free}} \\
DrPO \cite{jiang2026drifting} & 32.04 & 22.90 & 1.29 & 27.06 & \underline{6.79} & 0.72 \\
RWTD \cite{wang2026aligning} & 32.45 & \textbf{23.04} & 1.36 & \textbf{27.61} & \textbf{6.80} & \textbf{0.75} \\ 
\rowcolor{oursblue}
\rowcolor{oursblue} 
\textbf{Ours} & \textbf{32.74} & \underline{22.92} & \textbf{1.39} & \underline{27.30} & 6.72 & \underline{0.74} \\ 
\bottomrule
\end{tabular}
\vspace{-6pt}
\end{table}

\paragraph{Results on SANA-Sprint at \boldmath$1024\times1024$.}
For $1024\times1024$ text-to-image generation, we post-train SANA-Sprint 1.6B \cite{chen2025sana} with the GenEval score \cite{ghosh2023geneval} as a non-differentiable target reward. Following RWTD \cite{wang2026aligning}, we adopt the same experimental setting and take the baseline results from their paper. Table~\ref{tab:geneval_sana} reports the results. Our method improves the overall score from 0.73 to 0.86 and achieves the best result among all compared methods. The improvement is most significant in position (0.54 to 0.86), counting (0.59 to 0.79), and color attribution (0.51 to 0.68), where base model struggles the most. Figure~\ref{fig:sample_geneval} shows qualitative comparisons. The base model and RWTD often generate a wrong number of objects or fail to generate all objects in the prompt. Our method instead generates the correct number of objects and satisfies the spatial relation.

We also post-train HPSv2 \cite{wu2023human} as a differentiable target reward and evaluate on PartiPrompts \cite{yu2022scaling}. As held-out rewards, we report PickScore, ImageReward, and the aesthetic score, which measure human preference as HPSv2 does.
In contrast, GenEval measures compositional correctness, which the target reward does not capture. We therefore use it to assess generalization beyond the target reward.
As shown in Table~\ref{tab:partiprompt_hpsv2}, our method improves the target reward from 30.31 to 32.74 and achieves the best result among gradient-free methods. The gradient-based methods achieve higher target rewards, since they directly use the reward gradient. However, DRaFT \cite{clark2024directly} lowers the CLIP score (27.53 to 25.73) and the GenEval score (0.73 to 0.62). Our method instead achieves the best ImageReward among gradient-free methods and improves the GenEval score (0.73 to 0.75).

\begin{figure}[t]
  \centering
  \includegraphics[width=\linewidth]{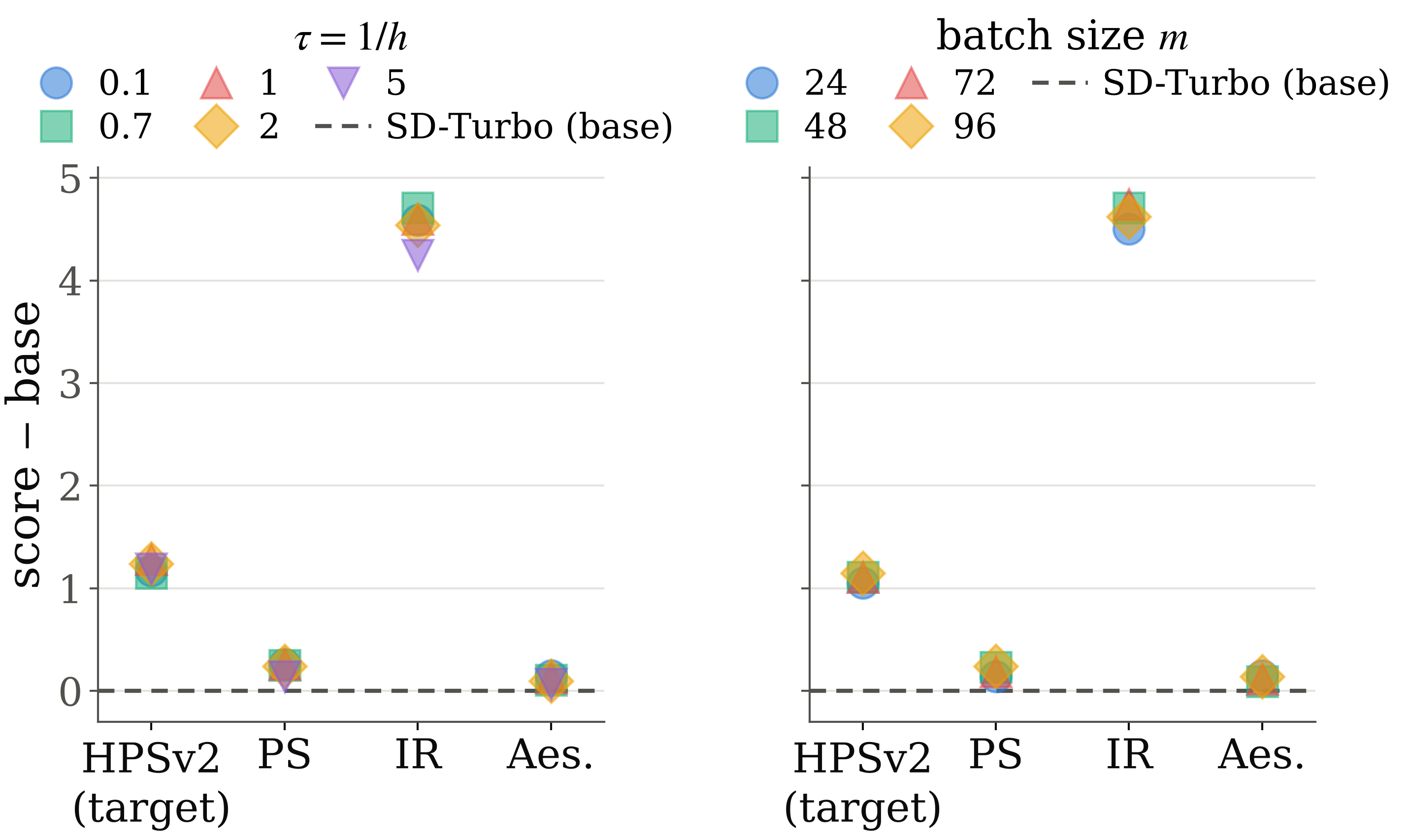}
  \caption{{\textbf{Ablation on the step size $h$ and the target batch size $m$.} SD-Turbo is post-trained with HPSv2 as the target reward. Each point shows the score gain over the base model (dashed line).}}
  \label{fig:ablation}
  \vspace{-6pt}
\end{figure}

\paragraph{Ablation studies.}
We conduct ablation studies on the step size $h$ in Eq. \ref{eq:crw} and the target batch size $m$. We post-train SD-Turbo \cite{sauer2024adversarial} with HPSv2 as the target reward. As shown in the left panel of Figure~\ref{fig:ablation}, our method is robust to various step sizes. The target reward remains nearly constant and above the base model for $\tau = 1/h$ from 0.1 to 5.0. This result shows the stability of our method to the step size as a backward method. Our method is also robust to the target batch size. Drifting-based models are known to be sensitive to the target batch size \cite{deng2026generativemodelingdrifting,jiang2026drifting}. In contrast, the right panel of Figure~\ref{fig:ablation} shows that our method remains stable for $m$ from 24 to 96. This result implies that the mini-batch approximation of Eq. \ref{eq:suot_crw} is not sensitive to $m$. 

\begin{table}[t]
\centering
\caption{\textbf{Ablation on online and offline training on SD-Turbo (512$\times$512).} All metrics are evaluated on the Pick-a-Pic v2 test set. Within each block, the first column is the target reward.}
\label{tab:ablation_online_offline}
\small
\setlength{\tabcolsep}{2pt}
\renewcommand{\arraystretch}{1.05}
\resizebox{\columnwidth}{!}{%
\begin{tabular}{@{}l cccc @{\hspace{5pt}} cccc@{}}
\toprule
 & \multicolumn{4}{c}{\textbf{PickScore}}
 & \multicolumn{4}{c}{\textbf{HPSv2}} \\
\cmidrule(lr){2-5} \cmidrule(lr){6-9}
 & PS & HPSv2 & IR & AES & HPSv2 & PS & IR & AES \\
Setting
 & $\uparrow$ (target) & $\uparrow$ & $\uparrow$ & $\uparrow$
 & $\uparrow$ (target) & $\uparrow$ & $\uparrow$ & $\uparrow$ \\
\midrule
SD-Turbo \cite{sauer2024adversarial}
 & 21.80 & 27.26 & 5.55 & 6.04
 & 27.26 & 21.80 & 5.55 & 6.04 \\
\midrule
\textbf{Ours} (Offline)
 & 22.25 & 27.90 & 8.83 & 6.20
 & 28.12 & \textbf{22.15} & \textbf{10.20} & \textbf{6.13} \\
\textbf{Ours} (Online)
 & \textbf{22.36} & \textbf{28.15} & \textbf{10.23} & \textbf{6.22}
 & \textbf{28.49} & 22.08 & 10.00 & 6.11 \\
\bottomrule
\end{tabular}%
}
\vspace{-6pt}
\end{table}

Additionally, we compare the online and offline variants in Section~\ref{subsec:BD} on SD-Turbo. In Table~\ref{tab:ablation_online_offline}, the online variant achieves higher target rewards for both PS (22.36 vs.\ 22.25) and HPSv2 (28.49 vs.\ 28.12). Unlike DrPO \cite{jiang2026drifting}, whose offline variant is reported to be unstable due to scarce preference pairs, our offline variant performs comparably to the online variant.

\section{Conclusion}
\label{sec:conclusion}

In this work, we proposed Backward Drifting, a stable training method for one-step generators. Existing drifting-based methods \cite{deng2026generativemodelingdrifting,han2026one} based on the forward Euler step, which can be unstable \cite{xu2024forward,xu2025forward,santambrogio2017euclidean,halmos2025implicit}. Our method solves each backward Euler step, i.e., the JKO step, as an S-UOT problem. This update requires neither adversarial training nor reward gradients. We prove that the reward-tilted distribution is a fixed point of our method. Moreover, the KL-regularized reward objective improves at every step for any step size. We show that our method is more stable than the forward method in the 2D experiment. In the image experiments, we also show that our method achieves state-of-the-art GenEval fine-tuning performance on SANA-Sprint. 
As a limitation, our method still underperforms gradient-based methods on differentiable rewards. 


{
    \small
    \bibliographystyle{ieeenat_fullname}
    \bibliography{main}

\begin{thebibliography}{56}
\providecommand{\natexlab}[1]{#1}
\providecommand{\url}[1]{\texttt{#1}}
\expandafter\ifx\csname urlstyle\endcsname\relax
  \providecommand{\doi}[1]{doi: #1}\else
  \providecommand{\doi}{doi: \begingroup \urlstyle{rm}\Url}\fi

\bibitem[Alvarez-Melis et~al.(2021)Alvarez-Melis, Schiff, and Mroueh]{alvarez2021optimizing}
David Alvarez-Melis, Yair Schiff, and Youssef Mroueh.
\newblock Optimizing functionals on the space of probabilities with input convex neural networks.
\newblock \emph{arXiv preprint arXiv:2106.00774}, 2021.

\bibitem[Ambrosio et~al.(2005)Ambrosio, Gigli, and Savar{\'e}]{ambrosio2005gradient}
Luigi Ambrosio, Nicola Gigli, and Giuseppe Savar{\'e}.
\newblock \emph{Gradient flows: in metric spaces and in the space of probability measures}.
\newblock Springer, 2005.

\bibitem[Black et~al.(2024)Black, Janner, Du, Kostrikov, and Levine]{black2024training}
Kevin Black, Michael Janner, Yilun Du, Ilya Kostrikov, and Sergey Levine.
\newblock Training diffusion models with reinforcement learning.
\newblock In \emph{International Conference on Learning Representations}, pages 4965--4987, 2024.

\bibitem[Bunne et~al.(2022)Bunne, Papaxanthos, Krause, and Cuturi]{bunne2022proximal}
Charlotte Bunne, Laetitia Papaxanthos, Andreas Krause, and Marco Cuturi.
\newblock Proximal optimal transport modeling of population dynamics.
\newblock In \emph{International Conference on Artificial Intelligence and Statistics}, pages 6511--6528. PMLR, 2022.

\bibitem[Cao et~al.(2026)Cao, Wei, and Liu]{cao2026gradient}
Jiarui Cao, Zixuan Wei, and Yuxin Liu.
\newblock Gradient flow drifting: Generative modeling via wasserstein gradient flows of kde-approximated divergences.
\newblock \emph{arXiv preprint arXiv:2603.10592}, 2026.

\bibitem[Chen et~al.(2025)Chen, Xue, Zhao, Yu, Paul, Chen, Cai, Han, and Xie]{chen2025sana}
Junsong Chen, Shuchen Xue, Yuyang Zhao, Jincheng Yu, Sayak Paul, Junyu Chen, Han Cai, Song Han, and Enze Xie.
\newblock Sana-sprint: One-step diffusion with continuous-time consistency distillation.
\newblock In \emph{2025 IEEE/CVF International Conference on Computer Vision (ICCV)}, pages 16185--16195. IEEE, 2025.

\bibitem[Cheng et~al.(2024)Cheng, Lu, Tan, and Xie]{cheng2024convergence}
Xiuyuan Cheng, Jianfeng Lu, Yixin Tan, and Yao Xie.
\newblock Convergence of flow-based generative models via proximal gradient descent in wasserstein space.
\newblock \emph{IEEE Transactions on Information Theory}, 70\penalty0 (11):\penalty0 8087--8106, 2024.

\bibitem[Chizat et~al.(2018)Chizat, Peyr{\'e}, Schmitzer, and Vialard]{chizat2018unbalanced}
Lenaic Chizat, Gabriel Peyr{\'e}, Bernhard Schmitzer, and Fran{\c{c}}ois-Xavier Vialard.
\newblock Unbalanced optimal transport: Dynamic and kantorovich formulations.
\newblock \emph{Journal of Functional Analysis}, 274\penalty0 (11):\penalty0 3090--3123, 2018.

\bibitem[Choi et~al.(2024)Choi, Choi, and Kang]{choi2024scalable}
Jaemoo Choi, Jaewoong Choi, and Myungjoo Kang.
\newblock Scalable wasserstein gradient flow for generative modeling through unbalanced optimal transport.
\newblock \emph{arXiv preprint arXiv:2402.05443}, 2024.

\bibitem[Clark et~al.(2024)Clark, Vicol, Swersky, and Fleet]{clark2024directly}
Kevin Clark, Paul Vicol, Kevin Swersky, and David Fleet.
\newblock Directly fine-tuning diffusion models on differentiable rewards.
\newblock In \emph{International Conference on Learning Representations}, pages 4793--4822, 2024.

\bibitem[Cuturi(2013)]{cuturi2013sinkhorn}
Marco Cuturi.
\newblock Sinkhorn distances: Lightspeed computation of optimal transport.
\newblock \emph{Advances in neural information processing systems}, 26, 2013.

\bibitem[Deng et~al.(2009)Deng, Dong, Socher, Li, Li, and Fei-Fei]{5206848}
Jia Deng, Wei Dong, Richard Socher, Li-Jia Li, Kai Li, and Li Fei-Fei.
\newblock Imagenet: A large-scale hierarchical image database.
\newblock In \emph{2009 IEEE Conference on Computer Vision and Pattern Recognition}, pages 248--255, 2009.

\bibitem[Deng et~al.(2026)Deng, Li, Li, Du, and He]{deng2026generativemodelingdrifting}
Mingyang Deng, He Li, Tianhong Li, Yilun Du, and Kaiming He.
\newblock Generative modeling via drifting, 2026.

\bibitem[Dutta et~al.(2026{\natexlab{a}})Dutta, Chen, Hahm, and Choudhury]{dutta2026tilt}
Debottam Dutta, Jianchong Chen, Jaehoon Hahm, and Romit~Roy Choudhury.
\newblock Tilt: Model-intrinsic reward alignment for compositional diffusion.
\newblock \emph{arXiv preprint arXiv:2607.21606}, 2026{\natexlab{a}}.

\bibitem[Dutta et~al.(2026{\natexlab{b}})Dutta, Chen, Rajagopalan, Wei, and Roy~Choudhury]{dutta2026steer}
Debottam Dutta, Jianchong Chen, Rajalaxmi Rajagopalan, Yu-Lin Wei, and Romit Roy~Choudhury.
\newblock Steer away from mode collisions: Improving composition in diffusion models.
\newblock In \emph{International Conference on Learning Representations}, pages 24087--24111, 2026{\natexlab{b}}.

\bibitem[Esser et~al.(2024)Esser, Kulal, Blattmann, Entezari, M{\"u}ller, Saini, Levi, Lorenz, Sauer, Boesel, et~al.]{esser2024scaling}
Patrick Esser, Sumith Kulal, Andreas Blattmann, Rahim Entezari, Jonas M{\"u}ller, Harry Saini, Yam Levi, Dominik Lorenz, Axel Sauer, Frederic Boesel, et~al.
\newblock Scaling rectified flow transformers for high-resolution image synthesis.
\newblock In \emph{Forty-first international conference on machine learning}, 2024.

\bibitem[Fan et~al.(2021)Fan, Zhang, Taghvaei, and Chen]{fan2021variational}
Jiaojiao Fan, Qinsheng Zhang, Amirhossein Taghvaei, and Yongxin Chen.
\newblock Variational wasserstein gradient flow.
\newblock \emph{arXiv preprint arXiv:2112.02424}, 2021.

\bibitem[Fan et~al.(2025)Fan, Shen, Cheng, Chen, Liang, and Liu]{fan2025online}
Jiajun Fan, Shuaike Shen, Chaoran Cheng, Yuxin Chen, Chumeng Liang, and Ge Liu.
\newblock Online reward-weighted fine-tuning of flow matching with wasserstein regularization.
\newblock In \emph{The Thirteenth International Conference on Learning Representations}, 2025.

\bibitem[Fan et~al.(2023)Fan, Watkins, Du, Liu, Ryu, Boutilier, Abbeel, Ghavamzadeh, Lee, and Lee]{fan2023dpok}
Ying Fan, Olivia Watkins, Yuqing Du, Hao Liu, Moonkyung Ryu, Craig Boutilier, Pieter Abbeel, Mohammad Ghavamzadeh, Kangwook Lee, and Kimin Lee.
\newblock Dpok: Reinforcement learning for fine-tuning text-to-image diffusion models.
\newblock \emph{Advances in neural information processing systems}, 36:\penalty0 79858--79885, 2023.

\bibitem[Geng et~al.(2026)Geng, Deng, Bai, Kolter, and He]{geng2026mean}
Zhengyang Geng, Mingyang Deng, Xingjian Bai, Zico Kolter, and Kaiming He.
\newblock Mean flows for one-step generative modeling.
\newblock \emph{Advances in Neural Information Processing Systems}, 38:\penalty0 75460--75482, 2026.

\bibitem[Ghosh et~al.(2023)Ghosh, Hajishirzi, and Schmidt]{ghosh2023geneval}
Dhruba Ghosh, Hannaneh Hajishirzi, and Ludwig Schmidt.
\newblock Geneval: An object-focused framework for evaluating text-to-image alignment.
\newblock \emph{Advances in Neural Information Processing Systems}, 36:\penalty0 52132--52152, 2023.

\bibitem[Gretton et~al.(2026)Gretton, Wenliang, Galashov, Thornton, De~Bortoli, and Doucet]{gretton2026wasserstein}
Arthur Gretton, Li~Kevin Wenliang, Alexandre Galashov, James Thornton, Valentin De~Bortoli, and Arnaud Doucet.
\newblock On the wasserstein gradient flow interpretation of drifting models.
\newblock \emph{arXiv preprint arXiv:2605.05118}, 2026.

\bibitem[Halmos and Hanin(2025)]{halmos2025implicit}
Peter Halmos and Boris Hanin.
\newblock Implicit bias of the jko scheme.
\newblock \emph{arXiv preprint arXiv:2511.14827}, 2025.

\bibitem[Han et~al.(2026)Han, Li, Guo, Xu, Ermon, and Cand{\`e}s]{han2026one}
Jiaqi Han, Puheng Li, Qiushan Guo, Renyuan Xu, Stefano Ermon, and Emmanuel~J Cand{\`e}s.
\newblock One-step generative modeling via wasserstein gradient flows.
\newblock \emph{arXiv preprint arXiv:2605.11755}, 2026.

\bibitem[Heusel et~al.(2017)Heusel, Ramsauer, Unterthiner, Nessler, and Hochreiter]{heusel2017gans}
Martin Heusel, Hubert Ramsauer, Thomas Unterthiner, Bernhard Nessler, and Sepp Hochreiter.
\newblock Gans trained by a two time-scale update rule converge to a local nash equilibrium.
\newblock \emph{Advances in neural information processing systems}, 30, 2017.

\bibitem[Hwang et~al.(2026)Hwang, Han, Chun, Park, and Choi]{hwang2026reward}
Hoseong Hwang, Woorim Han, Joungin Chun, Jinseong Park, and Jaewoong Choi.
\newblock Reward-guided fine-tuning of one-step generative models via wasserstein gradient flow.
\newblock \emph{arXiv preprint arXiv:2608.29647}, 2026.

\bibitem[Jiang et~al.(2026)Jiang, Wen, and Liu]{jiang2026drifting}
Zhou Jiang, Yandong Wen, and Zhen Liu.
\newblock Drifting preference optimization for one-step generative models.
\newblock \emph{arXiv preprint arXiv:2606.02521}, 2026.

\bibitem[Jordan et~al.(1998)Jordan, Kinderlehrer, and Otto]{jordan1998variational}
Richard Jordan, David Kinderlehrer, and Felix Otto.
\newblock The variational formulation of the fokker--planck equation.
\newblock \emph{SIAM journal on mathematical analysis}, 29\penalty0 (1):\penalty0 1--17, 1998.

\bibitem[Kirstain et~al.(2023)Kirstain, Polyak, Singer, Matiana, Penna, and Levy]{kirstain2023pick}
Yuval Kirstain, Adam Polyak, Uriel Singer, Shahbuland Matiana, Joe Penna, and Omer Levy.
\newblock Pick-a-pic: An open dataset of user preferences for text-to-image generation.
\newblock \emph{Advances in neural information processing systems}, 36:\penalty0 36652--36663, 2023.

\bibitem[Labs(2024)]{flux2024}
Black~Forest Labs.
\newblock Flux.
\newblock \url{https://github.com/black-forest-labs/flux}, 2024.

\bibitem[Lai et~al.(2026)Lai, Nguyen, Murata, Takida, Uesaka, Mitsufuji, Ermon, and Tao]{lai2026unified}
Chieh-Hsin Lai, Bac Nguyen, Naoki Murata, Yuhta Takida, Toshimitsu Uesaka, Yuki Mitsufuji, Stefano Ermon, and Molei Tao.
\newblock A unified view of score-based and drifting models.
\newblock \emph{arXiv preprint arXiv:2603.07514}, 2026.

\bibitem[Lee et~al.(2026)Lee, Kang, Kim, Sim, Shin, Kim, Yun, Lee, Choi, Lee, et~al.]{lee2026aligning}
Jaewoo Lee, Hyeongyu Kang, Dohyun Kim, Kyuil Sim, Woocheol Shin, Minsu Kim, Taeyoung Yun, Jeongjae Lee, Sanghyeok Choi, Tabitha~Edith Lee, et~al.
\newblock Aligning few-step generative models by amortizing sample-based variational inference.
\newblock \emph{arXiv preprint arXiv:2605.26552}, 2026.

\bibitem[Liu et~al.(2024)Liu, Akhgari, Visheratin, Kamko, Xu, Shrirao, Lambert, Souza, Doshi, and Li]{liu2024playground}
Bingchen Liu, Ehsan Akhgari, Alexander Visheratin, Aleks Kamko, Linmiao Xu, Shivam Shrirao, Chase Lambert, Joao Souza, Suhail Doshi, and Daiqing Li.
\newblock Playground v3: Improving text-to-image alignment with deep-fusion large language models.
\newblock \emph{arXiv preprint arXiv:2409.10695}, 2024.

\bibitem[Liu and Wang(2016)]{liu2016stein}
Qiang Liu and Dilin Wang.
\newblock Stein variational gradient descent: A general purpose bayesian inference algorithm.
\newblock \emph{Advances in neural information processing systems}, 29, 2016.

\bibitem[Liu et~al.(2026)Liu, Xiao, Domingo~i Enrich, Liu, and Zhang]{liu2026value}
Zhen Liu, Tim Xiao, Carles Domingo~i Enrich, Weiyang Liu, and Dinghuai Zhang.
\newblock Value gradient guidance for flow matching alignment.
\newblock \emph{Advances in Neural Information Processing Systems}, 38:\penalty0 11372--11404, 2026.

\bibitem[Mescheder et~al.(2018)Mescheder, Geiger, and Nowozin]{mescheder2018training}
Lars Mescheder, Andreas Geiger, and Sebastian Nowozin.
\newblock Which training methods for gans do actually converge?
\newblock In \emph{International conference on machine learning}, pages 3481--3490. PMLR, 2018.

\bibitem[Mokrov et~al.(2021)Mokrov, Korotin, Li, Genevay, Solomon, and Burnaev]{mokrov2021large}
Petr Mokrov, Alexander Korotin, Lingxiao Li, Aude Genevay, Justin~M Solomon, and Evgeny Burnaev.
\newblock Large-scale wasserstein gradient flows.
\newblock \emph{Advances in Neural Information Processing Systems}, 34:\penalty0 15243--15256, 2021.

\bibitem[Nesterov(2013)]{nesterov2013introductory}
Yurii Nesterov.
\newblock \emph{Introductory lectures on convex optimization: A basic course}.
\newblock Springer Science \& Business Media, 2013.

\bibitem[Oquab et~al.(2023)Oquab, Darcet, Moutakanni, Vo, Szafraniec, Khalidov, Fernandez, Haziza, Massa, El-Nouby, et~al.]{oquab2023dinov2}
Maxime Oquab, Timoth{\'e}e Darcet, Th{\'e}o Moutakanni, Huy Vo, Marc Szafraniec, Vasil Khalidov, Pierre Fernandez, Daniel Haziza, Francisco Massa, Alaaeldin El-Nouby, et~al.
\newblock Dinov2: Learning robust visual features without supervision.
\newblock \emph{arXiv preprint arXiv:2304.07193}, 2023.

\bibitem[Radford(2021)]{radford2021learning}
A Radford.
\newblock Learning transferable visual models from natural language supervision.
\newblock \emph{arXiv preprint arXiv:2103.00020}, 2021.

\bibitem[Rafailov et~al.(2023)Rafailov, Sharma, Mitchell, Manning, Ermon, and Finn]{rafailov2023direct}
Rafael Rafailov, Archit Sharma, Eric Mitchell, Christopher~D Manning, Stefano Ermon, and Chelsea Finn.
\newblock Direct preference optimization: Your language model is secretly a reward model.
\newblock \emph{Advances in neural information processing systems}, 36:\penalty0 53728--53741, 2023.

\bibitem[Salim et~al.(2020)Salim, Korba, and Luise]{salim2020wasserstein}
Adil Salim, Anna Korba, and Giulia Luise.
\newblock The wasserstein proximal gradient algorithm.
\newblock \emph{Advances in Neural Information Processing Systems}, 33:\penalty0 12356--12366, 2020.

\bibitem[Santambrogio(2017)]{santambrogio2017euclidean}
Filippo Santambrogio.
\newblock $\{$Euclidean, metric, and Wasserstein$\}$ gradient flows: an overview.
\newblock \emph{Bulletin of Mathematical Sciences}, 7\penalty0 (1):\penalty0 87--154, 2017.

\bibitem[Sauer et~al.(2024)Sauer, Lorenz, Blattmann, and Rombach]{sauer2024adversarial}
Axel Sauer, Dominik Lorenz, Andreas Blattmann, and Robin Rombach.
\newblock Adversarial diffusion distillation.
\newblock In \emph{European Conference on Computer Vision}, pages 87--103. Springer, 2024.

\bibitem[Schmitzer(2019)]{schmitzer2019stabilized}
Bernhard Schmitzer.
\newblock Stabilized sparse scaling algorithms for entropy regularized transport problems.
\newblock \emph{SIAM Journal on Scientific Computing}, 41\penalty0 (3):\penalty0 A1443--A1481, 2019.

\bibitem[Schuhmann(2022)]{schuhmann2022aesthetic}
Christoph Schuhmann.
\newblock Improved aesthetic predictor.
\newblock \url{https://github.com/christophschuhmann/improved-aesthetic-predictor}, 2022.

\bibitem[Shao et~al.(2024)Shao, Wang, Zhu, Xu, Song, Bi, Zhang, Zhang, Li, Wu, et~al.]{shao2024deepseekmath}
Zhihong Shao, Peiyi Wang, Qihao Zhu, Runxin Xu, Junxiao Song, Xiao Bi, Haowei Zhang, Mingchuan Zhang, YK Li, Yang Wu, et~al.
\newblock Deepseekmath: Pushing the limits of mathematical reasoning in open language models.
\newblock \emph{arXiv preprint arXiv:2402.03300}, 2024.

\bibitem[Silverman(2018)]{silverman2018density}
Bernard~W Silverman.
\newblock \emph{Density estimation for statistics and data analysis}.
\newblock Routledge, 2018.

\bibitem[Tang et~al.(2024)Tang, Guo, Zheng, Calandriello, Cao, Tarassov, Munos, Pires, Valko, Cheng, et~al.]{tang2024understanding}
Yunhao Tang, Daniel~Zhaohan Guo, Zeyu Zheng, Daniele Calandriello, Yuan Cao, Eugene Tarassov, R{\'e}mi Munos, Bernardo~{\'A}vila Pires, Michal Valko, Yong Cheng, et~al.
\newblock Understanding the performance gap between online and offline alignment algorithms.
\newblock \emph{arXiv preprint arXiv:2405.08448}, 2024.

\bibitem[Wallace et~al.(2024)Wallace, Dang, Rafailov, Zhou, Lou, Purushwalkam, Ermon, Xiong, Joty, and Naik]{wallace2024diffusion}
Bram Wallace, Meihua Dang, Rafael Rafailov, Linqi Zhou, Aaron Lou, Senthil Purushwalkam, Stefano Ermon, Caiming Xiong, Shafiq Joty, and Nikhil Naik.
\newblock Diffusion model alignment using direct preference optimization.
\newblock In \emph{2024 IEEE/CVF Conference on Computer Vision and Pattern Recognition (CVPR)}, pages 8228--8238. IEEE, 2024.

\bibitem[Wang et~al.(2026)Wang, Cheng, and Ying]{wang2026aligning}
Austin Wang, Ziheng Cheng, and Lexing Ying.
\newblock Aligning one-step generative models with reward-weighted transport distillation.
\newblock \emph{arXiv preprint arXiv:2609.30840}, 2026.

\bibitem[Wu et~al.(2023)Wu, Hao, Sun, Chen, Zhu, Zhao, and Li]{wu2023human}
Xiaoshi Wu, Yiming Hao, Keqiang Sun, Yixiong Chen, Feng Zhu, Rui Zhao, and Hongsheng Li.
\newblock Human preference score v2: A solid benchmark for evaluating human preferences of text-to-image synthesis.
\newblock \emph{arXiv preprint arXiv:2306.09341}, 2023.

\bibitem[Xu et~al.(2023)Xu, Liu, Wu, Tong, Li, Ding, Tang, and Dong]{xu2023imagereward}
Jiazheng Xu, Xiao Liu, Yuchen Wu, Yuxuan Tong, Qinkai Li, Ming Ding, Jie Tang, and Yuxiao Dong.
\newblock Imagereward: Learning and evaluating human preferences for text-to-image generation.
\newblock \emph{Advances in Neural Information Processing Systems}, 36:\penalty0 15903--15935, 2023.

\bibitem[Xu and Li(2024)]{xu2024forward}
Yewei Xu and Qin Li.
\newblock Forward-euler time-discretization for wasserstein gradient flows can be wrong.
\newblock \emph{arXiv preprint arXiv:2406.08209}, 2024.

\bibitem[Xu and Li(2025)]{xu2025forward}
Yewei Xu and Qin Li.
\newblock Forward euler for wasserstein gradient flows: Breakdown and regularization.
\newblock \emph{arXiv preprint arXiv:2509.13260}, 2025.

\bibitem[Yu et~al.(2022)Yu, Xu, Koh, Luong, Baid, Wang, Vasudevan, Ku, Yang, Ayan, et~al.]{yu2022scaling}
Jiahui Yu, Yuanzhong Xu, Jing~Yu Koh, Thang Luong, Gunjan Baid, Zirui Wang, Vijay Vasudevan, Alexander Ku, Yinfei Yang, Burcu~Karagol Ayan, et~al.
\newblock Scaling autoregressive models for content-rich text-to-image generation.
\newblock \emph{arXiv preprint arXiv:2206.10789}, 2\penalty0 (3):\penalty0 5, 2022.

\end{thebibliography}
}

\clearpage
\appendix


\section{Proofs}
\label{app:proofs}

\begin{prop1}[Fixed point of Backward Drifting]
Let $g_k$ be the stepwise map of Backward Drifting in Eq.~\eqref{eq:stepwise_map}. If $\rho_k = \rho^{r}$, then $g_k(x) = x$ for $\rho^{r}$-almost every $x$.
\end{prop1}

\begin{proof}
The transport plan $\pi^\star$ minimizes the following objective over all plans $\pi$ with source marginal $\rho_k$: 
\begin{equation*}
    J(\pi) = \frac{1}{2h} \int \|x - y\|^2 \, d\pi(x, y) + D_{\mathrm{KL}}(\pi_1 \,\|\, \rho^{r}).
\end{equation*}
Both terms are non-negative, so $J(\pi) \geq 0$. When $\rho_k = \rho^{r}$, the identity coupling $(\mathrm{id}, \mathrm{id})_\# \rho^{r}$ has source marginal $\rho_k$ and attains $J = 0$. The minimum value is zero, so the transport cost of $\pi^\star$ is also zero. This gives $y = x$ for $\pi^\star$-almost every $(x, y)$, and $\pi^\star$ coincides with the identity coupling. Its conditional distribution is $\pi^\star(\cdot \mid x) = \delta_x$, and the barycentric projection gives
\begin{equation*}
    g_k(x) = \mathbb{E}_{y \sim \pi^\star(\cdot \mid x)}[y] = x
\end{equation*}
for $\rho^{r}$-almost every $x$. In particular, $\rho_{k+1} = \rho^{r}$.
\end{proof}

\begin{prop2}[Stable reward improvement]
Suppose that $r$ is bounded and define the KL-regularized reward objective
\begin{equation}
    \mathcal{R}_\alpha(\rho) = \mathbb{E}_{\rho}[r] - \alpha \, D_{\mathrm{KL}}(\rho \,\|\, \rho_0).
\end{equation}
Consider the stepwise map of Backward Drifting with any step size $h > 0$:
\begin{equation}
    g_k(x) = \mathbb{E}_{y \sim \pi^\star(\cdot \mid x)}[y], \quad \rho_{k+1} = \pi^\star_1.
\end{equation}
Assume that a minimizer $\pi^\star$ exists at each step. Then, for all $k \geq 0$,
\begin{equation}\label{eq:supp_rwbound}
    \mathcal{R}_\alpha(\rho_{k+1}) \geq \mathcal{R}_\alpha(\rho_k) + \frac{\alpha}{2h} \, \mathbb{E}_{x \sim \rho_k} \|g_k(x) - x\|^2.
\end{equation}
\end{prop2}

\begin{proof}
Let $\mathcal{F}(\rho) = D_{\mathrm{KL}}(\rho \,\|\, \rho^{r})$ denote the energy. By the definition of the reward-tilted distribution $\rho^{r} \propto \exp(r/\alpha)\,\rho_0$,
\begin{equation}
    \log \frac{\rho}{\rho^{r}} = \log \frac{\rho}{\rho_0} - \frac{r}{\alpha} + \log Z.
\end{equation}
Integrating against any $\rho$ with $\mathcal{F}(\rho) < \infty$ gives
\begin{equation}
\begin{aligned}
    \mathcal{F}(\rho) &= D_{\mathrm{KL}}(\rho \,\|\, \rho_0) - \frac{1}{\alpha} \mathbb{E}_{\rho}[r] + \log Z \\
    &= \log Z - \frac{1}{\alpha} \mathcal{R}_\alpha(\rho).
\end{aligned}
\label{eq:supp_identity}
\end{equation}
The distribution $\rho_{k+1} = \pi^\star_1$ is the minimizer of the JKO step:
\begin{equation}
    \rho_{k+1} = \arg\min_{\rho} \; \frac{1}{2h} W_2^2(\rho, \rho_k) + \mathcal{F}(\rho).
    \label{eq:supp_jko}
\end{equation}
At $\rho = \rho_k$, the Wasserstein term vanishes and the objective equals $\mathcal{F}(\rho_k)$. Since $\rho_{k+1}$ is the minimizer, its objective value cannot exceed $\mathcal{F}(\rho_k)$:
\begin{equation}
    \mathcal{F}(\rho_{k+1}) + \frac{1}{2h} W_2^2(\rho_{k+1}, \rho_k) \leq \mathcal{F}(\rho_k).
\end{equation}
Substituting Eq.~\eqref{eq:supp_identity} into both sides and multiplying by $\alpha$ gives
\begin{equation}
    \mathcal{R}_\alpha(\rho_{k+1}) \geq \mathcal{R}_\alpha(\rho_k) + \frac{\alpha}{2h} W_2^2(\rho_{k+1}, \rho_k).
    \label{eq:supp_w2_bound}
\end{equation}
We now bound $W_2^2(\rho_{k+1}, \rho_k)$ from below. The plan $\pi^\star$ is then an optimal coupling of $\rho_k$ and $\rho_{k+1}$, and its transport cost equals $W_2^2(\rho_{k+1}, \rho_k)$. Applying Jensen's inequality to $\pi^\star(\cdot \mid x)$ gives
\begin{equation}
\begin{aligned}
    W_2^2(\rho_{k+1}, \rho_k)
    &= \mathbb{E}_{x \sim \rho_k} \mathbb{E}_{y \sim \pi^\star(\cdot \mid x)} \|y - x\|^2 \\
    &\geq \mathbb{E}_{x \sim \rho_k} \|g_k(x) - x\|^2.
\end{aligned}
\end{equation}
Combining this with Eq.~\eqref{eq:supp_w2_bound} gives Eq.~\eqref{eq:supp_rwbound}.
\end{proof}

\section{Step limit of the forward method}\label{app:hmax_theory}

The energy $\mathcal F(\rho)=D_{\mathrm{KL}}(\rho\,\|\,\rho^r)$ splits into a potential part and an entropy part,
\begin{equation}
\mathcal F(\rho)=\underbrace{\int U\,\mathrm d\rho}_{\mathcal F_{\mathrm{pot}}(\rho)}+\underbrace{\int\rho\log\rho\,\mathrm dx}_{\mathcal F_{\mathrm{ent}}(\rho)},\qquad U=-\log\rho^r ,
\end{equation}
so that the drift field of \cref{eq:fwd} is $V_k=-\nabla U-\nabla\log\rho_k$. We show that, for the potential part alone, the forward step in the Wasserstein space decreases the energy whenever $h<2/L_{\mathrm{pot}}$, and we compute $L_{\mathrm{pot}}$ for our target. The descent lemma in the literature is a Euclidean result, so the point of this section is the argument, which follows \citet{salim2020wasserstein}, that carries it over to $W_2$. We then explain why the entropy part, which this argument does not cover, does not move the divergence boundary.

\paragraph{Euclidean descent lemma.}
Let $U:\mathbb R^d\to\mathbb R$ have curvature at most $L$, i.e., $\nabla^2U(x)\preceq LI$ for all $x$. Then $U$ satisfies the $L$-smoothness inequality~\citep[Lemma~1.2.3]{nesterov2013introductory}
\begin{equation}
U(y)\le U(x)+\langle\nabla U(x),y-x\rangle+\frac L2\lVert y-x\rVert^2 .
\end{equation}
Setting $y=x-h\nabla U(x)$ gives the descent lemma for a single point,
\begin{equation}\label{eq:hmax_E}
U\big(x-h\nabla U(x)\big)\le U(x)-h\Big(1-\frac{Lh}{2}\Big)\lVert\nabla U(x)\rVert^2 .
\end{equation}

\paragraph{From the Euclidean space to $W_2$.}
The first variation of $\mathcal F_{\mathrm{pot}}$ is $U$, so the velocity of its Wasserstein gradient flow is $-\nabla U$: every particle descends $U$ independently of the others. The forward Euler step in the Wasserstein space is the push-forward~\citep[Eqs.~(14), (17)]{salim2020wasserstein}
\begin{equation}
\rho_{k+1}=(\mathrm{id}-h\nabla U)_\#\rho_k .
\end{equation}
By the transfer lemma $\int\varphi\,\mathrm d(\Phi_\#\mu)=\int\varphi\circ\Phi\,\mathrm d\mu$~\citep[Eq.~(2)]{salim2020wasserstein} with $\varphi=U$, $\Phi=\mathrm{id}-h\nabla U$ and $\mu=\rho_k$,
\begin{equation}\label{eq:hmax_P}
\begin{aligned}
\mathcal F_{\mathrm{pot}}(\rho_{k+1}) &=\int U\,\mathrm d\big((\mathrm{id}-h\nabla U)_\#\rho_k\big) \\
&=\int U\big(x-h\nabla U(x)\big)\,\mathrm d\rho_k(x).
\end{aligned}
\end{equation}
Since $\mathcal F_{\mathrm{pot}}$ involves neither an interaction between particles nor the density, the energy change of the distribution is exactly the average of the Euclidean energy changes of the particles. This is the same structure by which the geodesic convexity of a potential energy reduces to the pointwise convexity of $U$ along the segments travelled by the particles~\citep{santambrogio2017euclidean}.

\paragraph{Descent in $W_2$.}
Integrating \eqref{eq:hmax_E} against $\rho_k$ and using \eqref{eq:hmax_P} on the left-hand side gives
\begin{equation}\label{eq:hmax_W}
\mathcal F_{\mathrm{pot}}(\rho_{k+1})\le\mathcal F_{\mathrm{pot}}(\rho_k)-h\Big(1-\frac{Lh}{2}\Big)\int\lVert\nabla U\rVert^2\,\mathrm d\rho_k.
\end{equation}
The integral is the squared norm of the Wasserstein gradient of $\mathcal F_{\mathrm{pot}}$ at $\rho_k$. Hence the forward step in $W_2$ decreases the potential energy monotonically whenever $0<h<2/L$, with the same constant $L$ as in the Euclidean case. At $h=2/L$, \eqref{eq:hmax_W} only guarantees that the energy does not increase, and for $h>2/L$ it guarantees nothing. For $U=-\log\rho^r$, we denote this constant by $L_{\mathrm{pot}}$, which is the $L$ in $h_{\max}=2/L$ of \cref{subsec:exp_2d}. The same constant also bounds the curvature of $\mathcal F_{\mathrm{pot}}$ in $W_2$. Along a $W_2$ geodesic $\mu_t=((1-t)\,\mathrm{id}+t\,\Psi)_\#\mu_0$ with optimal map $\Psi$, differentiating $\mathcal F_{\mathrm{pot}}(\mu_t)=\int U((1-t)x+t\Psi(x))\,\mathrm d\mu_0$ twice gives $\frac{\mathrm d^2}{\mathrm dt^2}\mathcal F_{\mathrm{pot}}(\mu_t)\le L\,W_2^2(\mu_0,\mu_1)$.

\section{Implementation details of the 2D experiment} \label{app:implementation}

\paragraph{Experiment setup details.} In \cref{fig:stab2d}, the target $\rho^r\propto e^{\tilde r/\alpha}\rho_0$ tilts the reference $\rho_0=\mathcal N(0,I)$ by the standardized reward $\tilde r=(\log p_{8g}-m_r)/s_r$, where $p_{8g}$ is a mixture of eight Gaussians of standard deviation $0.3$ placed on a circle of radius $2$, and $m_r$, $s_r$ are the mean and standard deviation of $\log p_{8g}$ over $2\times10^6$ samples of $\rho_0$. \cref{subsec:exp_2d} writes the reward as $r$ for brevity. All runs use the standardized $\tilde r$, so $\alpha$ there corresponds to $\alpha s_r$ for the raw reward $r$. Both methods start from the same $N=2048$ particles drawn from $\rho_0$ with a fixed seed. We sweep $13$ temperatures (reward scales) $\alpha\in[0.0125,0.8]$ spaced by a factor $\sqrt2$ and $24$ step sizes $h\in[3\times10^{-3},10]$ spaced logarithmically; the maps (the left panel of \cref{fig:stab2d}) show $h\le0.85$, and each run takes $K=\lceil 3/h\rceil$ steps. The backward step solves the source-fixed unbalanced OT problem by log-domain Sinkhorn iterations with $\varepsilon$-scaling~\citep{schmitzer2019stabilized} until the dual error falls below $10^{-9}$, over a pool of $4096$ samples of $\rho_0$ that is drawn once and reused at every step. Each particle $x_i$ then moves to a sample $y_j$ drawn with probability proportional to $P_{ij}$, rather than to the barycentric projection $\hat g_k(x_i)$ in \cref{eq:barycentric}, and no generator is trained, so there is no amortization error. The forward KDE uses the kernel variance $\sigma_{\kappa}^2=0.005$, and the backward Sinkhorn solver uses the entropic coefficient $\varepsilon=0.05$.

The functional $\mathcal F_\sigma(\rho)=D_{\mathrm{KL}}(\rho*\mathcal N(0,\sigma^2 I)\,\|\,\rho^r)$ smooths the particles with a Gaussian kernel of variance $\sigma^2=0.005$, so that the empirical measure $\rho_k=\frac1N\sum_{j}\delta_{x_j}$ has a density $q(z)=\frac1N\sum_{j}\mathcal N(z|x_j,\sigma^2 I)$. We estimate the expectation over $\rho_k*\mathcal N(0,\sigma^2I)$ by Monte Carlo with $16$ draws per particle, $z_i^{(m)}=x_i+\sigma\xi_i^{(m)}$, $\xi_i^{(m)}\sim\mathcal N(0,I)$ ($16N=32768$ points), and average $\log q(z)-\log\rho^r(z)$ over them. The draws $\xi$ are fixed across steps and runs (common random numbers), so the curves in \cref{fig:stab2d} differ only through the particles. The target log-density $\log\rho^r(z)=\log\mathcal N(z|0,I)+\tilde r(z)/\alpha-\log Z_\alpha$ is exact up to its normalizer $Z_\alpha=\mathbb E_{\rho_0}[e^{\tilde r/\alpha}]$, which we estimate from the same $2\times10^6$ samples of $\rho_0$. The level $\mathcal F_\sigma(\rho^r)$ in \cref{fig:stab2d} is the same estimator evaluated on $N$ independent samples of $\rho^r$. It is positive because a finite mixture of $N$ kernels does not match $\rho^r$ exactly, and it is the lowest value a run with $N$ particles can be expected to reach. $\mathcal F_\sigma(\rho_0)$ is the estimator at the initial particles. An increase of $\mathcal F_\sigma$ is marked when it exceeds $0.01$. $W_2$ is computed exactly by solving the assignment problem, and the target samples are drawn from $\rho^r$ by importance resampling of $2\times10^6$ samples of $\rho_0$. The maps report every metric at the final step $K$; the sample panels use step $K$ for stable runs and the detected divergence step for diverged runs. All runs use double precision.

\paragraph{Predicted step limit $h_{\max}$ Implementation.}\label{app:hmax_2d_imple}
For the 8-Gaussian reward-tilting experiment (\cref{fig:stab2d}), we predict the step limit $h_{\max}$ and compare it with the stability boundary observed in practice.

The index $\ell=1,\dots,8$ numbers the modes. Unstarred quantities refer to the components of the reward mixture $p_{8g}$: $c_{\ell}$ is the center of component $\ell$ and $\sigma_m^2$ its variance. Quantities with a subscript $\ast$ refer to the modes of the target $\rho^r$: $c_\ast^{(\ell)}$ is the center of mode $\ell$ and $s_\ast^2$ its variance. When a single mode is discussed, we drop the index and write $c$, $c_\ast$.

The target is $\rho^r\propto e^{\tilde r/\alpha}\rho_0$ with $\rho_0=\mathcal N(0,I)$ and the standardized reward $\tilde r=(r-m_r)/s_r$, $r=\log p_{8g}$, where
\begin{equation}
p_{8g}(x)=\frac18\sum_{\ell=1}^{8}\mathcal N\big(x|c_{\ell},\sigma_m^2I\big)
\end{equation}
is the equally weighted mixture of eight Gaussians with centers $c_{\ell}$ on a circle of radius $2$ and standard deviation $\sigma_m=0.3$, and $m_r$, $s_r\approx4.74$ are the mean and standard deviation of $r$ under $\rho_0$. The potential is
\begin{equation}
U(x)=-\log\rho^r(x)=\frac{\lVert x\rVert^2}{2}-\frac{\tilde r(x)}{\alpha}+\mathrm{const}.
\end{equation}
Let $\gamma_\ell(x)=\mathcal N(x|c_\ell,\sigma_m^2I)\big/\sum_{\ell'}\mathcal N(x|c_{\ell'},\sigma_m^2I)$ be the posterior weight of component $\ell$ at $x$, i.e., the probability that $x$ was drawn from component $\ell$, and let $\bar c(x)=\sum_\ell\gamma_\ell(x)\,c_\ell$ be the posterior mean center. Then $\nabla r=-(x-\bar c(x))/\sigma_m^2$. Since $\nabla\gamma_\ell=\gamma_\ell\,(c_\ell-\bar c)/\sigma_m^2$, the Jacobian of $\bar c$ is $\mathrm{Cov}_{\gamma(x)}(c)/\sigma_m^2$, where $\mathrm{Cov}_{\gamma(x)}(c)=\sum_\ell\gamma_\ell(x)\,(c_\ell-\bar c(x))(c_\ell-\bar c(x))^\top$ is the covariance of the centers under the posterior weights. Therefore
\begin{align*}
\nabla^2r &= -\frac{1}{\sigma_m^2}I+\frac{1}{\sigma_m^4}\mathrm{Cov}_{\gamma(x)}(c),
\\
\nabla^2U &= \Big(1+\frac{1}{\alpha s_r\sigma_m^2}\Big)I-\frac{1}{\alpha s_r\sigma_m^4}\mathrm{Cov}_{\gamma(x)}(c).
\end{align*}
The covariance is positive semidefinite, so
\begin{align*}
&\nabla^2U\preceq L_{\mathrm{pot}}I,\\
&L_{\mathrm{pot}}=1+\frac{1}{\alpha s_r\sigma_m^2}=\frac{1}{s_\ast^2},\\
&h_{\max}=\frac{2}{L_{\mathrm{pot}}}=2s_\ast^2,
\end{align*}
where $s_\ast^2=\alpha s_r\sigma_m^2/(1+\alpha s_r\sigma_m^2)$ is the variance of each mode of $\rho^r$. The bound is attained where the covariance vanishes, i.e., at the mode centers, so $L_{\mathrm{pot}}$ is the exact supremum. A numerical evaluation of $\sup_x\lambda_{\max}(\nabla^2U(x))$ on a grid agrees with $1/s_\ast^2$ to six digits for $\alpha\in\{0.0125,0.1,0.8\}$. The negative curvature in the valleys between modes does not enter, because the descent lemma only needs the upper bound. Equivalently, near a center $c$ the corresponding component dominates, $r(x)\approx-\lVert x-c\rVert^2/(2\sigma_m^2)+\mathrm{const}$, so that
\begin{equation}
U(x)\approx\frac{\lVert x\rVert^2}{2}+\frac{\lVert x-c\rVert^2}{2\alpha s_r\sigma_m^2}+\mathrm{const},
\end{equation}
a quadratic with Hessian $L_{\mathrm{pot}}I$ and minimizer $c_\ast=(1-s_\ast^2)\,c$, the corresponding mode of $\rho^r$: multiplying by $\rho_0$ pulls each center toward the origin and narrows each mode. At $\alpha=0.1$, $L_{\mathrm{pot}}\approx24.4$ and $h_{\max}\approx0.082$.

This limit is the line drawn on the forward map of \cref{fig:stab2d} (left), and energy rises along it in every row. The right panel of \Cref{fig:stab2d} shows the same transition at $\alpha=0.1$: the forward particles recover the modes at $h=0.072<h_{\max}$, spread away from them at $h=0.10$ just above $h_{\max}$, and diverge from $h=0.15$ on. 
The backward metrics stay flat over the whole range.

We don't use entropy term to calculate $h_{\text{max}}$ because the entropy part is a bounded force and does not move the divergence boundary. 
The forward method estimates the score $\nabla\log\rho_k$ of the entropy part by a Gaussian kernel density estimate of variance $\sigma_\kappa^2$. Since the normalization of the kernel cancels,
\begin{align}
\hat s(x) &=\nabla\log\sum_{j=1}^{N}e^{-\lVert x-x_j\rVert^2/(2\sigma_\kappa^2)} \\
&=\frac{1}{\sigma_\kappa^2}\,\frac{\sum_j(x_j-x)\,e^{-\lVert x-x_j\rVert^2/(2\sigma_\kappa^2)}}{\sum_je^{-\lVert x-x_j\rVert^2/(2\sigma_\kappa^2)}}.
\end{align}
At a particle position $x=x_i$, the self-term makes the denominator at least $1$ and vanishes in the numerator. With $d_j=\lVert x_j-x_i\rVert$, each remaining term has norm $d_je^{-d_j^2/(2\sigma_\kappa^2)}$, which is maximal at $d_j=\sigma_\kappa$ with value $\sigma_\kappa/\sqrt e$, so that
\begin{equation}
\lVert\hat s(x_i)\rVert\le\frac{1}{\sigma_\kappa^2}\sum_{j\ne i}d_j\,e^{-d_j^2/(2\sigma_\kappa^2)}\le\frac{N-1}{\sqrt e\,\sigma_\kappa}=:B
\end{equation}
for every configuration of the particles: a Gaussian kernel pushes weakly at short range, because the distance is small, and at long range, because it decays exponentially. The forward step of \cref{eq:fwd} therefore splits into the potential step and a bounded perturbation,
\begin{equation}
g_k^{\mathrm{fwd}}(x)=x-h\nabla U(x)+h\,b_k(x),
\end{equation}
where $b_k=-\hat s$ and $\lVert b_k(x_i)\rVert\le B$.
Away from the boundaries between modes, the posterior concentrates on the nearest component, $\mathrm{Cov}_{\gamma(x)}(c)\to0$ and $\nabla U(x)=L_{\mathrm{pot}}(x-c_\ast)$, so a particle $x_k$ and its image $x_{k+1}=g_k^{\mathrm{fwd}}(x_k)$ satisfy
\begin{equation}
\lVert x_{k+1}-c_\ast\rVert\le|1-hL_{\mathrm{pot}}|\,\lVert x_k-c_\ast\rVert+hB .
\end{equation}
The term $hB$ does not grow with the distance and cannot change the amplification factor $|1-hL_{\mathrm{pot}}|$. If this factor is below $1$, then $\limsup_k\lVert x_k-c_\ast\rVert\le hB/(1-|1-hL_{\mathrm{pot}}|)$ and the particle stays bounded; if it is above $1$, the distance grows geometrically once it exceeds $hB/(|1-hL_{\mathrm{pot}}|-1)$. The divergence boundary is therefore $h=2/L_{\mathrm{pot}}$, and the entropy part only affects how accurately the scheme converges inside it (stationary variance, bias of the fixed point, oscillation). The constant $B$ is very loose ($B\approx1.8\times10^4$ for $N=2048$, $\sigma_{\kappa}^2=0.005$) and holds at the particle positions only, so we use it only for this structural statement, namely that the amplification factor deciding divergence depends on the potential alone, and not to claim that a given run stays bounded. The last step is a heuristic argument based on the linearization around the nearest mode.

\section{Implementation details of the image experiments}\label{app:implementation_image}

We use the online variant of Backward Drifting (Algorithm~\ref{alg:bd}) for all image experiments. Table~\ref{tab:hparam_image} summarizes the hyperparameters.

\paragraph{Training setup.}
For ImageNet, we fine-tune all parameters of MeanFlow SiT-XL/2~\cite{geng2026mean}, a one-step generator pre-trained on ImageNet $256\times256$. For text-to-image generation, we fine-tune two one-step generators with LoRA. Specifically, we use LoRA of rank 16 for SD-Turbo~\cite{sauer2024adversarial} at $512\times512$ and LoRA of rank 32 for SANA-Sprint 1.6B~\cite{chen2025sana} at $1024\times1024$. The sampling configuration of the base model and the LoRA target modules are the same as in DrPO~\cite{jiang2026drifting} for SD-Turbo and as in RWTD~\cite{wang2026aligning} for SANA-Sprint.

We solve the S-UOT problem in Eq.~\eqref{eq:suot_crw} on mini-batches. For each condition, we draw $n$ source samples and $m$ target samples, where the condition is a class label for MeanFlow and a text prompt for SD-Turbo and SANA-Sprint. For training efficiency, each mini-batch problem is approximated with the unbalanced Sinkhorn algorithm~\cite{chizat2018unbalanced}. This algorithm solves the entropic regularization of the problem with coefficient $\varepsilon$. We anneal $\varepsilon$ from 0.2 to its minimum $\varepsilon_{\min}$ for SD-Turbo and SANA-Sprint and fix it for MeanFlow. With the resulting transport plan, the generator is updated by $T$ inner gradient steps in each JKO step.

\paragraph{Feature space.}
We solve the S-UOT problem in Eq.~\eqref{eq:suot_crw} in a feature space. Drifting-based models are known to be feasible in a feature space~\cite{deng2026generativemodelingdrifting,jiang2026drifting}. A pre-trained feature extractor is therefore required. For MeanFlow, we use the latent MAE of \citet{deng2026generativemodelingdrifting}. For SD-Turbo and SANA-Sprint, we use DINOv2~\cite{oquab2023dinov2}.

\paragraph{Datasets and rewards.}
For MeanFlow, we train on the ImageNet dataset~\cite{5206848} with compressibility or CLIP-red as the target reward. FID is computed with 50{,}000 generated samples. For SD-Turbo, we train on the training prompts of Pick-a-Pic v2~\cite{kirstain2023pick} and evaluate on its test prompts. 
For SANA-Sprint, the training and evaluation prompts are the same as in RWTD. With HPSv2, we train on Pick-a-Pic prompts and evaluate on the 1{,}632 prompts of PartiPrompts~\cite{yu2022scaling}.
With GenEval, the training set consists of 800 prompts that are disjoint from the official evaluation set. We evaluate on the 553 official evaluation prompts. 

\paragraph{Baselines.}
For the ImageNet experiments, we follow the setup of RJKO \cite{hwang2026reward} and compare with DPO~\cite{rafailov2023direct} and RJKO~\cite{hwang2026reward}. For the SD-Turbo experiments, we follow the setup of DrPO~\cite{jiang2026drifting}. DRaFT~\cite{clark2024directly}, VGG-Flow$_{\text{1-step}}$~\cite{liu2026value}, DPO$_{\text{1-step}}$~\cite{rafailov2023direct}, PSO~\cite{wallace2024diffusion}, GRPO$_{\text{1-step}}$~\cite{shao2024deepseekmath}, and DrPO are reproduced with the official code of DrPO. RJKO~\cite{hwang2026reward} and RWTD~\cite{wang2026aligning} are reproduced under the same setup. For the SANA-Sprint experiments, the results of DRaFT, FAV~\cite{lee2026aligning}, DrPO, and RWTD are taken from RWTD paper~\cite{wang2026aligning}.

\begin{table}[h]
\centering
\caption{\textbf{Hyperparameters of the image experiments.}}
\label{tab:hparam_image}
\footnotesize
\setlength{\tabcolsep}{3pt}
\begin{tabular}{lcccc}
\toprule
 & MeanFlow & SD-Turbo & \multicolumn{2}{c}{SANA-Sprint} \\
\cmidrule(lr){2-2} \cmidrule(lr){3-3} \cmidrule(lr){4-5}
 & Comp. / CLIP-red & PS / HPSv2 & HPSv2 & GenEval \\
\midrule
LoRA rank & -- & 16 & 32 & 32 \\
Source samples $n$ & 32 & 32 & 24 & 24 \\
Target samples $m$ & 64 & 128 & 96 & 96 \\
Reward scale $\alpha$ & 0.3 & 0.35 & 0.15 & 0.10 \\
$\tau = 1/h$ & 1.0 & 0.3 & 0.3 & 0.3 \\
$\varepsilon_{\min}$ & 0.05 & 0.01 & 0.01 & 0.01 \\
Sinkhorn iterations & 10 & 15 & 15 & 15 \\
Inner iterations $T$ & 800 & 30 & 30 & 30 \\
Optimizer & AdamW & AdamW & AdamW & AdamW \\
Learning rate & $1\times10^{-4}$ & $4\times10^{-4}$ & $3\times10^{-4}$ & $3\times10^{-4}$ \\
Gradient steps & 4000 & 200 & 350 & 550 \\
\bottomrule
\end{tabular}
\end{table}

\section{Additional Results for the Image Experiments}

\paragraph{Training cost.}
Table~\ref{tab:cost_sdturbo} reports the training cost of gradient-free methods on SD-Turbo post-trained with HPSv2. All GPU hours are measured on NVIDIA A100 GPUs. Our method takes 24 GPU hours. This is comparable to RWTD~\cite{wang2026aligning} and lower than the other methods.

\begin{table}[h]
\centering
\caption{\textbf{Training cost comparison of gradient-free methods on SD-Turbo (512$\times$512) \cite{sauer2024adversarial} post-trained with HPSv2.} GPU hours are measured on NVIDIA A100 GPUs.}
\label{tab:cost_sdturbo}
\footnotesize
\setlength{\tabcolsep}{8pt}
\begin{tabular}{lc}
\toprule
Method & GPU hours $\downarrow$ \\
\midrule
\rowcolor{secgray}
\multicolumn{2}{l}{\textbf{Gradient-free}} \\
DPO\textsubscript{1-step} \cite{rafailov2023direct} & 48 \\
PSO \cite{wallace2024diffusion} & 47 \\
GRPO\textsubscript{1-step} \cite{shao2024deepseekmath} & 44 \\
DrPO \cite{jiang2026drifting} & 64 \\
RWTD \cite{wang2026aligning} & 21 \\
RJKO \cite{hwang2026reward} & 45 \\
\rowcolor{oursblue}
\textbf{Ours} & 24 \\
\bottomrule
\end{tabular}
\end{table}

\begin{table}[h]
\centering
\footnotesize
\caption{\textbf{Multi-reward post-training.} SANA-Sprint 1.6B is post-trained with a weighted sum of PickScore, the aesthetic score, and HPSv2 as the target reward. Ratios are listed in this order.}
\label{tab:multi_reward}
\setlength{\tabcolsep}{4pt}
\begin{tabular}{lccccc}
\toprule
 & \multicolumn{3}{c}{Target} & \multicolumn{2}{c}{Non-target} \\
\cmidrule(lr){2-4} \cmidrule(lr){5-6}
Method & PS$\uparrow$ & Aes.$\uparrow$ & HPSv2$\uparrow$ & CLIP$\uparrow$ & IR$\uparrow$ \\
\midrule
Base & 22.75 & 6.57 & 30.31 & 27.53 & 1.15 \\
\midrule
(1:1:1) & 22.96 & \textbf{6.94} & \textbf{32.52} & 27.40 & \textbf{1.39} \\
(2:2:1) & 22.99 & 6.88 & 32.00 & 27.67 & 1.36 \\
(3:1:1) & \textbf{23.03} & 6.81 & 32.18 & 27.66 & 1.37 \\
(6:3:1) & \textbf{23.03} & 6.83 & 31.97 & \textbf{27.71} & 1.36 \\
\bottomrule
\end{tabular}
\end{table}

\paragraph{Multi-reward post-training.}
Our method also applies to multi-reward post-training. We post-train SANA-Sprint 1.6B \cite{chen2025sana} with a weighted sum of PickScore, the aesthetic score, and HPSv2 \cite{kirstain2023pick,schuhmann2022aesthetic,wu2023human}. As shown in Table~\ref{tab:multi_reward}, our method improves all three target rewards over the base model for every ratio. A larger weight on PickScore leads to a higher PickScore (22.96 to 23.03). The held-out ImageReward also improves (1.15 to 1.39).

\begin{figure*}[t]
  \centering
  \setlength{\tabcolsep}{0.5pt}
  \setlength{\fboxsep}{0pt}
  \begin{tabular}{ccccccccc}
    \small\textbf{SD-Turbo} &
    \small\textbf{DPO} &
    \small\textbf{DRaFT} &
    \small\textbf{VGGFlow} &
    \small\textbf{SPO} &
    \small\textbf{GRPO} &
    \small\textbf{DrPO} &
    \small\textbf{RJKO} &
    \small\textbf{Ours} \\
    \includegraphics[width=0.105\textwidth]{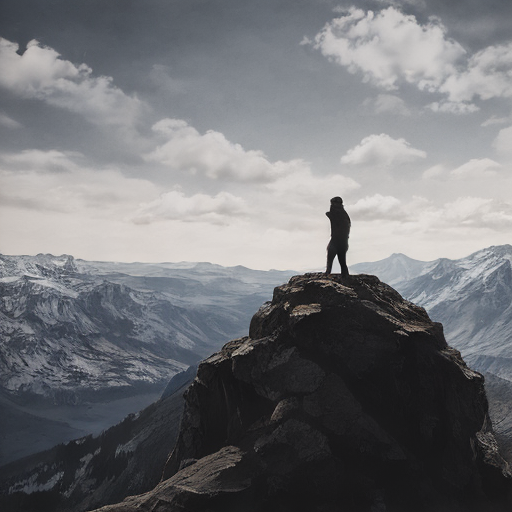} &
    \includegraphics[width=0.105\textwidth]{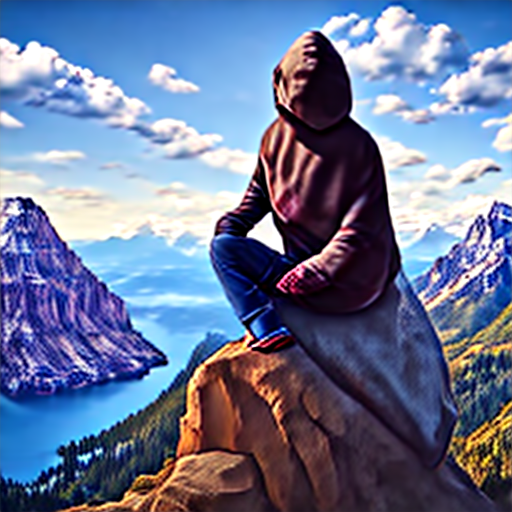} &
    \includegraphics[width=0.105\textwidth]{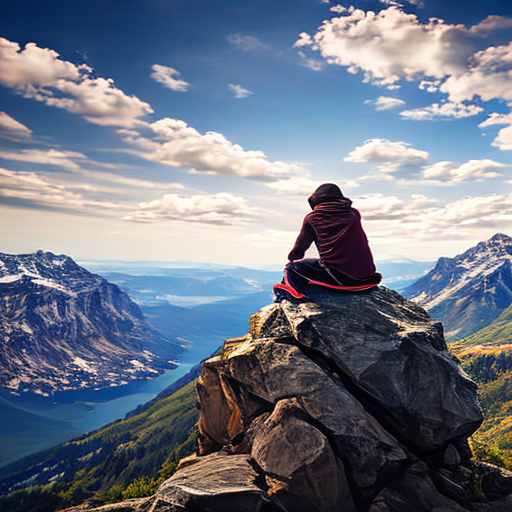} &
    \includegraphics[width=0.105\textwidth]{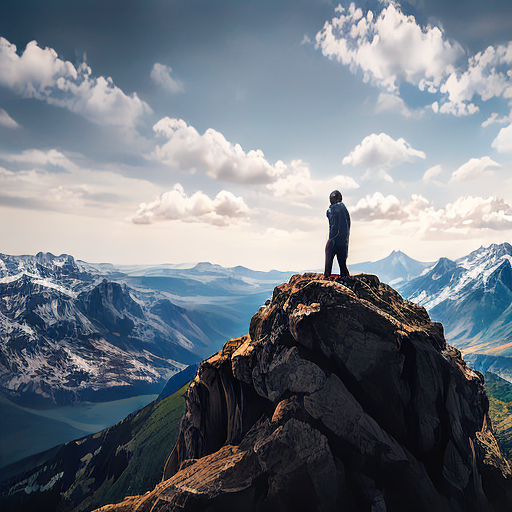} &
    \includegraphics[width=0.105\textwidth]{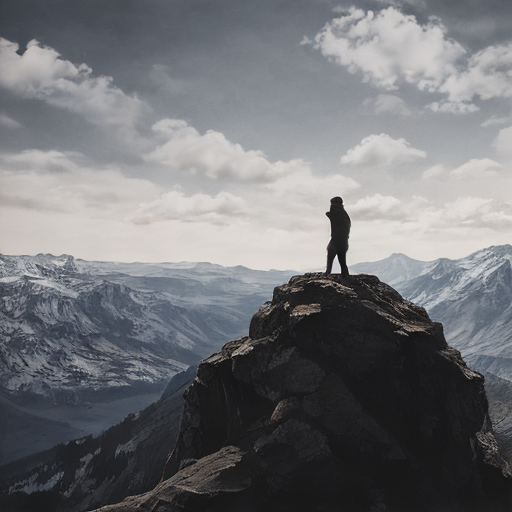} &
    \includegraphics[width=0.105\textwidth]{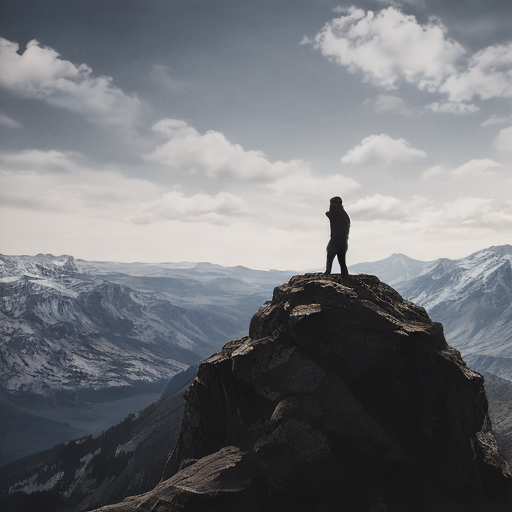} &
    \includegraphics[width=0.105\textwidth]{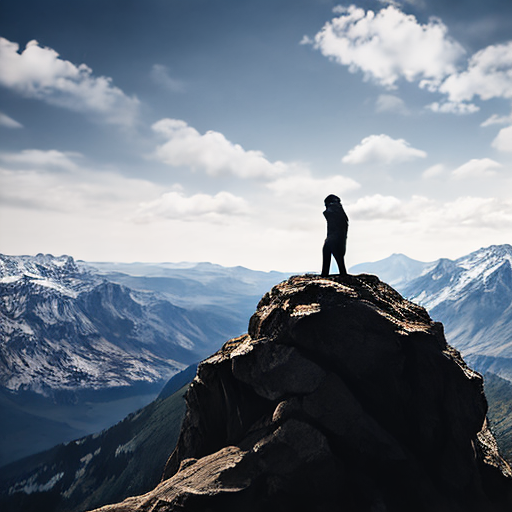} &
    \includegraphics[width=0.105\textwidth]{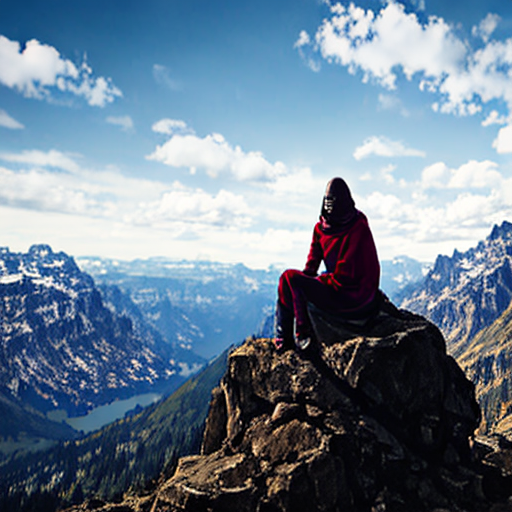} &
    \raisebox{1.2pt}{\setlength{\fboxrule}{1.2pt}\fbox{\includegraphics[width=\dimexpr0.105\textwidth-2.4pt]{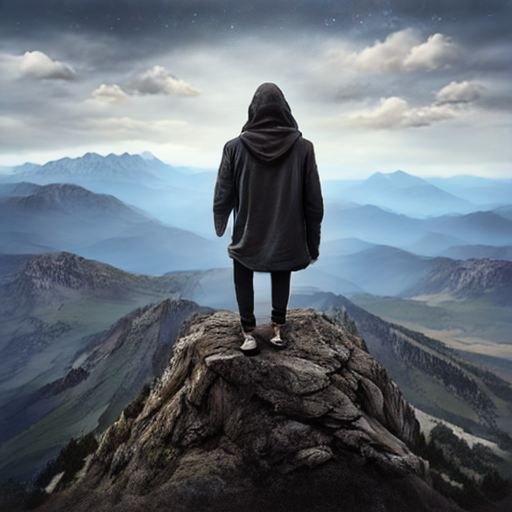}}} \\
    \multicolumn{9}{c}{\small Hooded guy on top of mountain, artistic} \\[4pt]
    \includegraphics[width=0.105\textwidth]{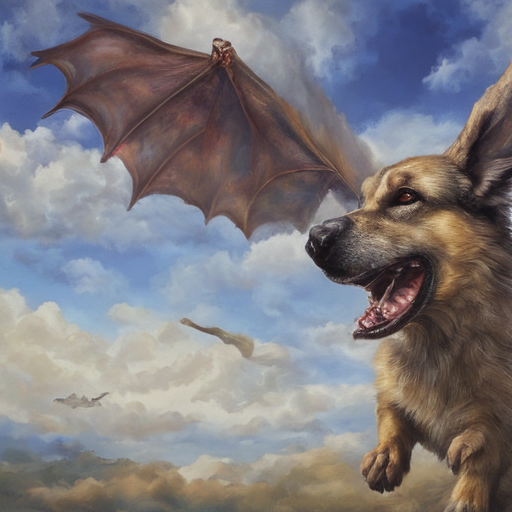} &
    \includegraphics[width=0.105\textwidth]{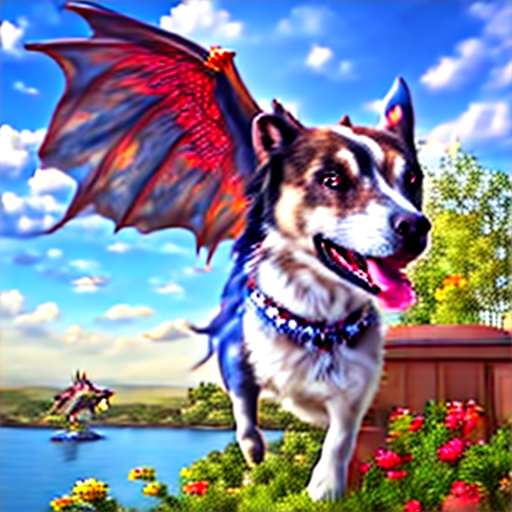} &
    \includegraphics[width=0.105\textwidth]{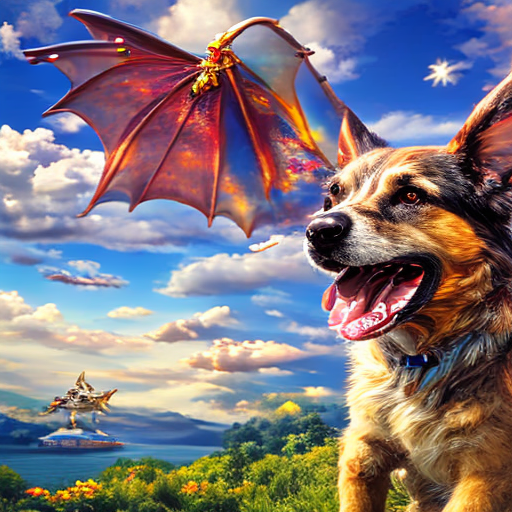} &
    \includegraphics[width=0.105\textwidth]{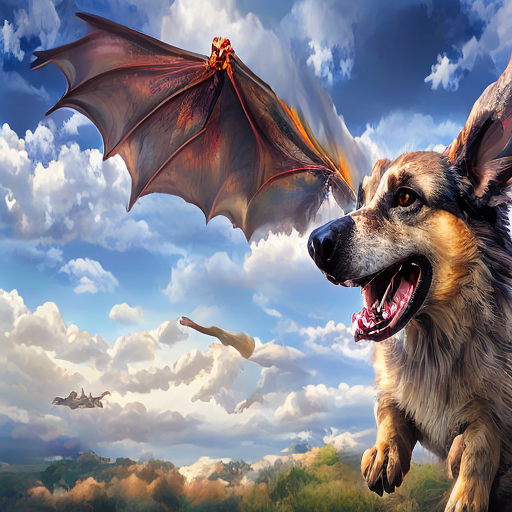} &
    \includegraphics[width=0.105\textwidth]{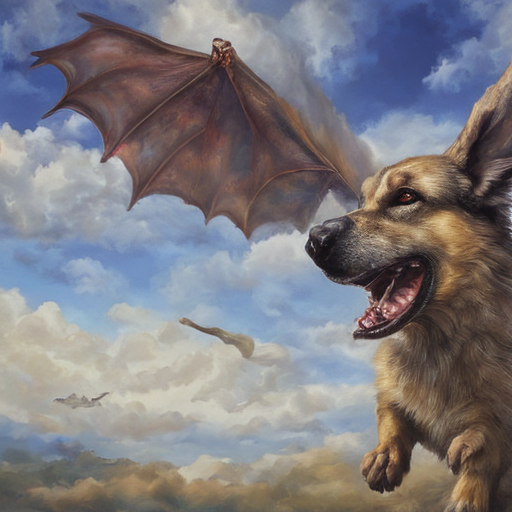} &
    \includegraphics[width=0.105\textwidth]{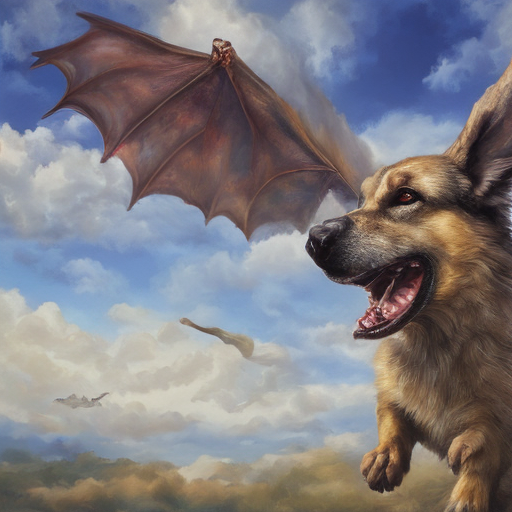} &
    \includegraphics[width=0.105\textwidth]{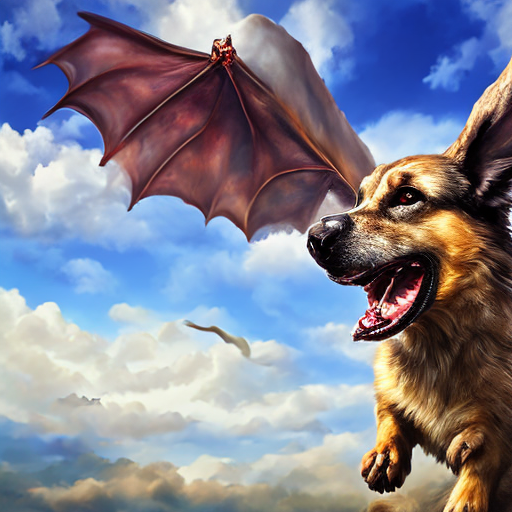} &
    \includegraphics[width=0.105\textwidth]{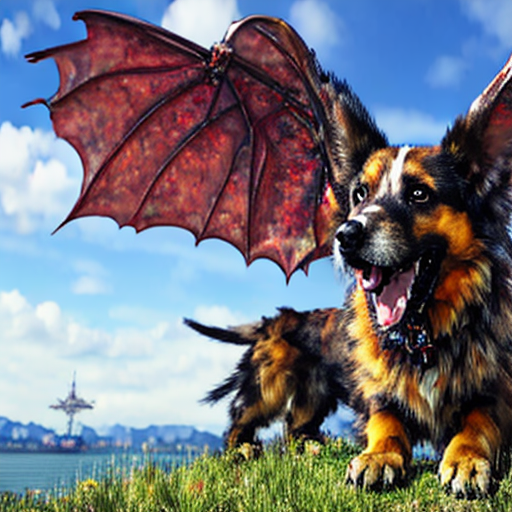} &
    \raisebox{1.2pt}{\setlength{\fboxrule}{1.2pt}\fbox{\includegraphics[width=\dimexpr0.105\textwidth-2.4pt]{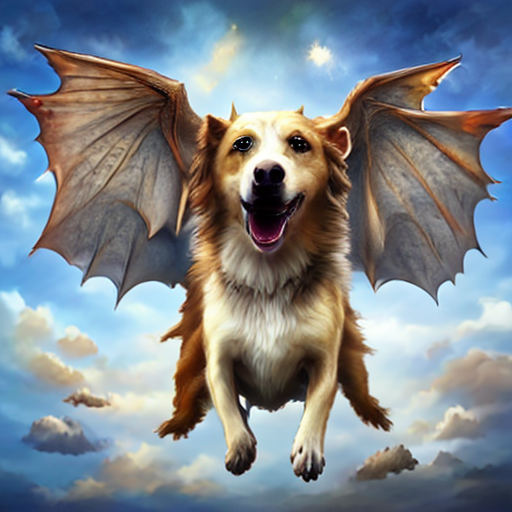}}} \\
    \multicolumn{9}{c}{\small An image hyper realistic of a dog in the sky with dragon wings} \\[4pt]
    \includegraphics[width=0.105\textwidth]{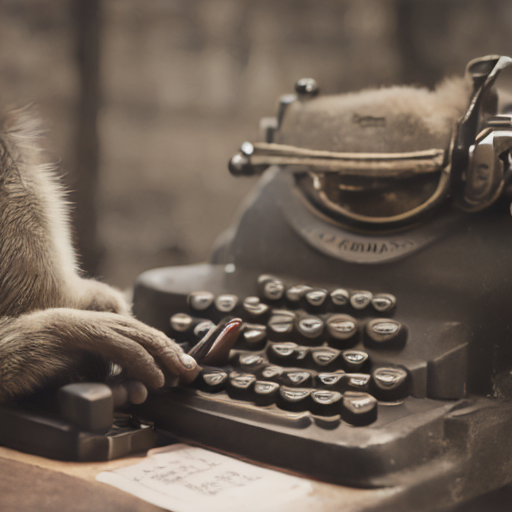} &
    \includegraphics[width=0.105\textwidth]{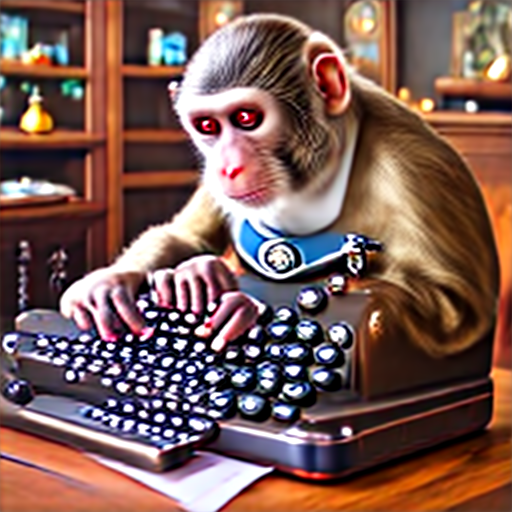} &
    \includegraphics[width=0.105\textwidth]{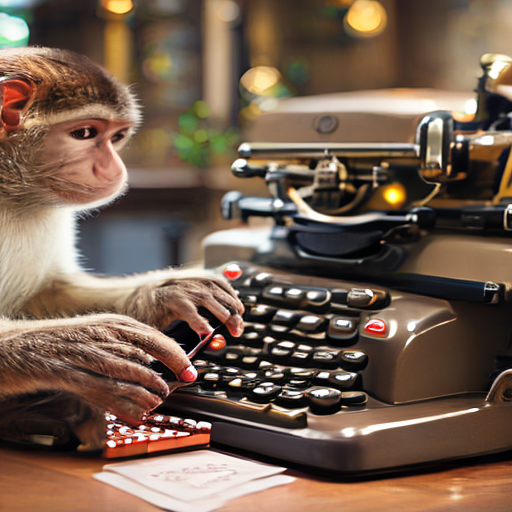} &
    \includegraphics[width=0.105\textwidth]{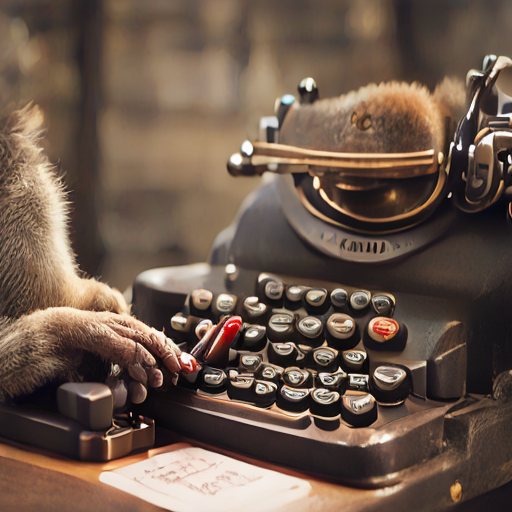} &
    \includegraphics[width=0.105\textwidth]{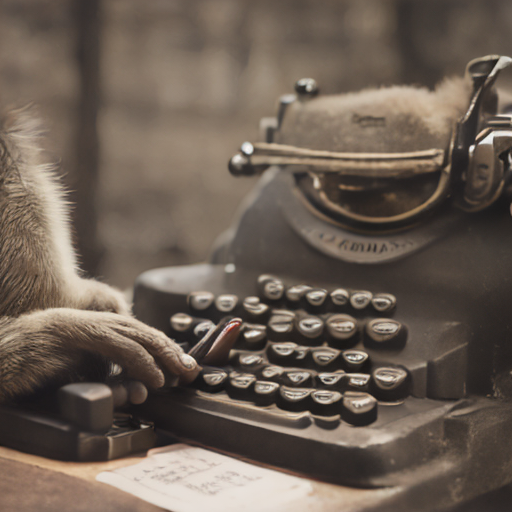} &
    \includegraphics[width=0.105\textwidth]{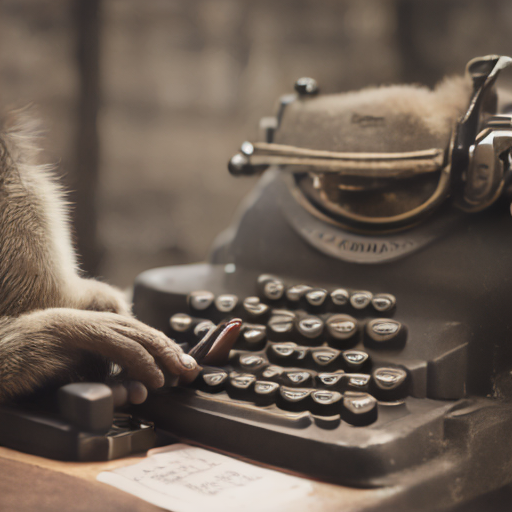} &
    \includegraphics[width=0.105\textwidth]{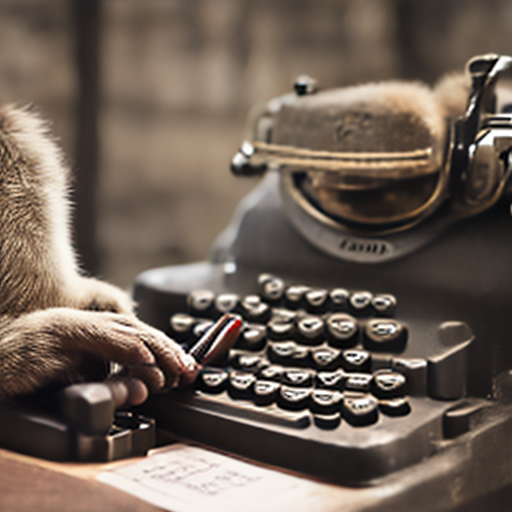} &
    \includegraphics[width=0.105\textwidth]{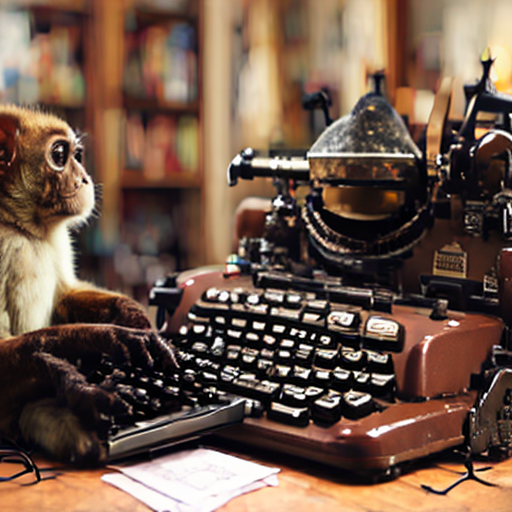} &
    \raisebox{1.2pt}{\setlength{\fboxrule}{1.2pt}\fbox{\includegraphics[width=\dimexpr0.105\textwidth-2.4pt]{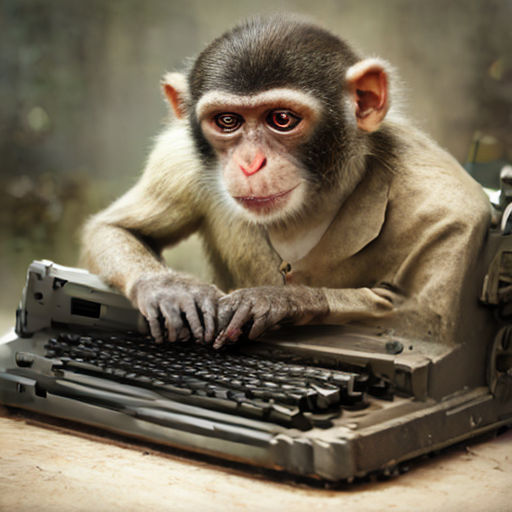}}} \\
    \multicolumn{9}{c}{\small A monkey typing on a typewriter} \\[4pt]
    \includegraphics[width=0.105\textwidth]{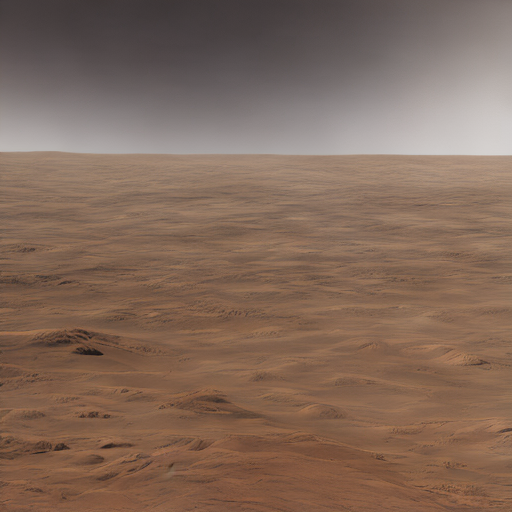} &
    \includegraphics[width=0.105\textwidth]{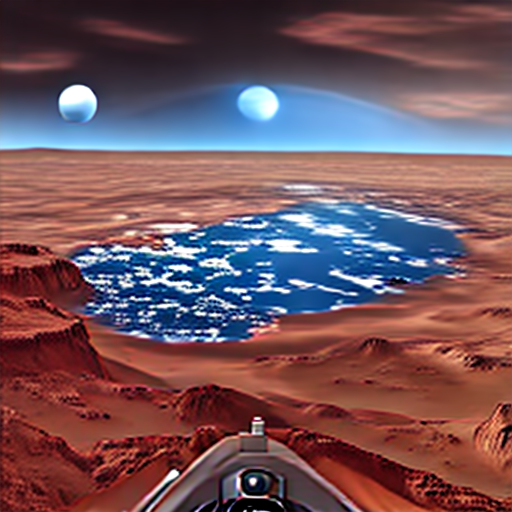} &
    \includegraphics[width=0.105\textwidth]{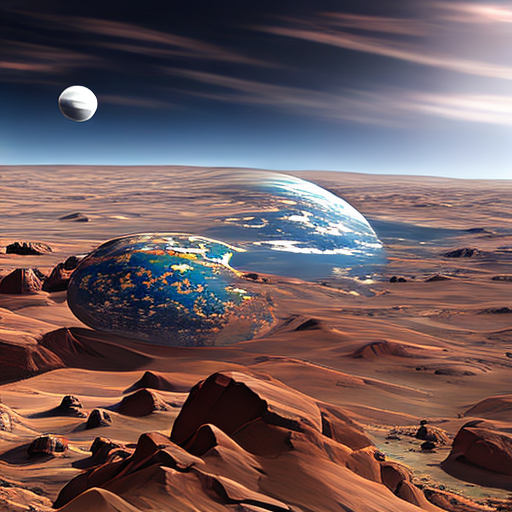} &
    \includegraphics[width=0.105\textwidth]{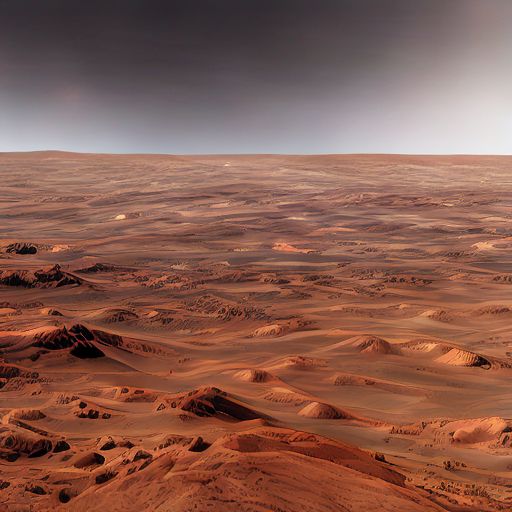} &
    \includegraphics[width=0.105\textwidth]{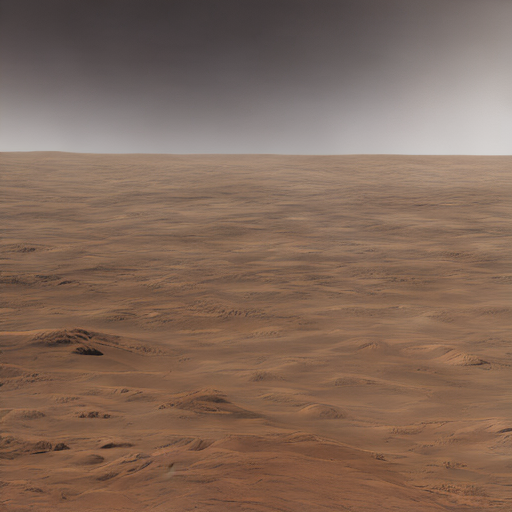} &
    \includegraphics[width=0.105\textwidth]{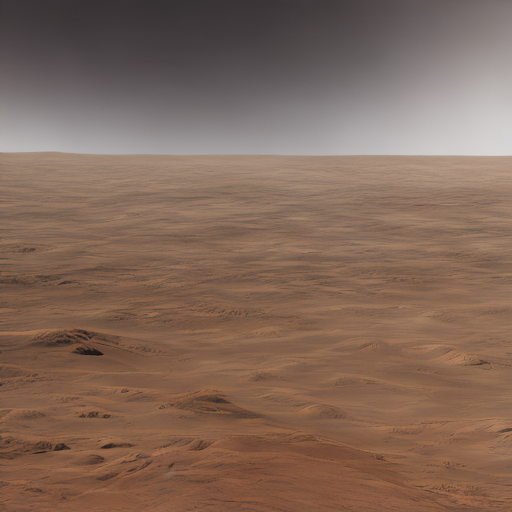} &
    \includegraphics[width=0.105\textwidth]{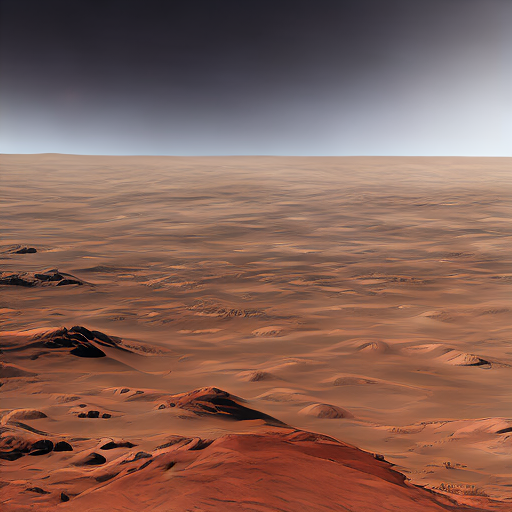} &
    \includegraphics[width=0.105\textwidth]{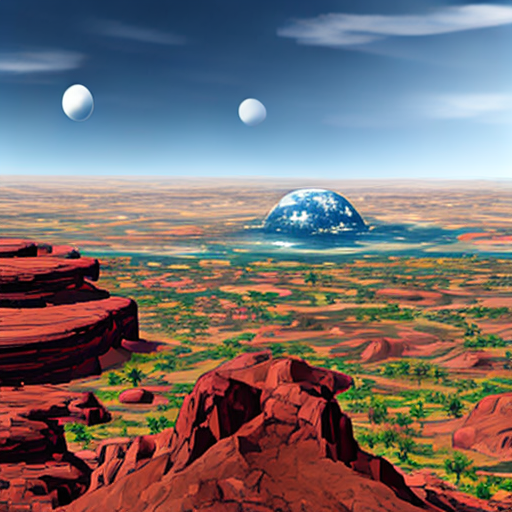} &
    \raisebox{1.2pt}{\setlength{\fboxrule}{1.2pt}\fbox{\includegraphics[width=\dimexpr0.105\textwidth-2.4pt]{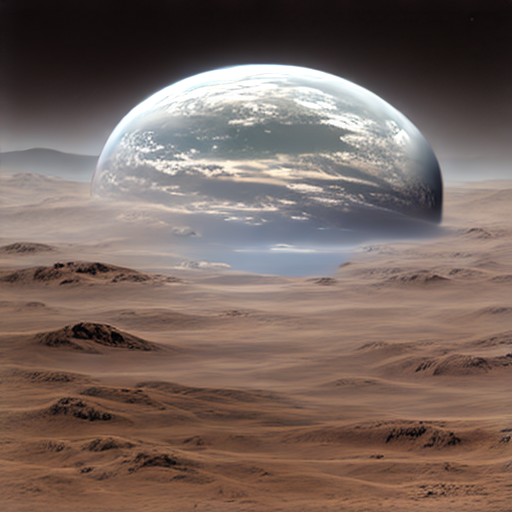}}} \\
    \multicolumn{9}{c}{\small Earth from mars} \\
  \end{tabular}
  \vspace{-6pt}
    \caption{\textbf{Qualitative comparison of samples generated by SD-Turbo (512$\times$512) \cite{sauer2024adversarial} post-trained with HPSv2.} Each column corresponds to a post-training method and each row corresponds to a prompt. For each prompt, all models generate from the same seed.}
  \label{fig:qual_sdturbo}
\end{figure*}

\paragraph{Additional qualitative results on image datasets.}
We provide additional qualitative comparisons of models post-trained with HPSv2~\cite{wu2023human}. Figure~\ref{fig:qual_sdturbo} compares our method with the baselines on SD-Turbo. Figure~\ref{fig:sample_hps} compares our method with the base model and RWTD~\cite{wang2026aligning} on SANA-Sprint.

\end{document}